\documentclass{article} % For LaTeX2e
\usepackage[preprint]{./arxiv/iclr2027_conference}
\usepackage{times}

\renewcommand{\paragraph}[1]{%
  \par\vspace{-\parskip}\vspace{4pt}%
  \noindent\textbf{#1}\ }
  
\usepackage{amsmath,amsfonts,bm}

\def\eqref#1{equation~\ref{#1}}
\def\1{\bm{1}}

\def\vtheta{{\bm{\theta}}}
\def\va{{\bm{a}}}
\def\vb{{\bm{b}}}

\def\vd{{\bm{d}}}
\def\ve{{\bm{e}}}

\def\vh{{\bm{h}}}

\def\vp{{\bm{p}}}

\def\vu{{\bm{u}}}
\def\vv{{\bm{v}}}

\def\vx{{\bm{x}}}

\def\vz{{\bm{z}}}

\def\mE{{\bm{E}}}

\def\mG{{\bm{G}}}

\def\mI{{\bm{I}}}

\def\mW{{\bm{W}}}

\def\mZ{{\bm{Z}}}

\DeclareMathAlphabet{\mathsfit}{\encodingdefault}{\sfdefault}{m}{sl}
\SetMathAlphabet{\mathsfit}{bold}{\encodingdefault}{\sfdefault}{bx}{n}

\def\gA{{\mathcal{A}}}

\def\gD{{\mathcal{D}}}

\def\gN{{\mathcal{N}}}
\def\gO{{\mathcal{O}}}

\def\gX{{\mathcal{X}}}

\usepackage{hyperref}
\usepackage{xurl}
\usepackage{url}

\usepackage{booktabs}
\usepackage{amsfonts}
\usepackage{nicefrac}
\usepackage{microtype}
\usepackage{xcolor}
\usepackage{amsmath}
\usepackage{amssymb}
\usepackage{amsthm}
\usepackage{mathtools}
\usepackage{graphicx}
\usepackage{multirow}
\usepackage{enumitem}
\usepackage[capitalize,noabbrev]{cleveref}

\newtheorem{definition}{Definition}
\newtheorem{lemma}{Lemma}

\newtheorem{theorem}{Theorem}
\newtheorem{corollary}{Corollary}

\usepackage{algorithm}
\usepackage{algpseudocode}

\usepackage{booktabs}
\usepackage{pifont}
\usepackage{needspace}

\newcommand{\cmark}{\ding{51}}
\newcommand{\xmark}{\ding{55}}

\newcommand{\encoder}{h}
\newcommand{\projector}{g}

\newcommand{\vphi}{\boldsymbol{\phi}}
\newcommand{\learnedlabels}{\mathcal{O}^{\mathrm{learned}}}

\newcommand{\privateclasses}{\mathcal{Y}^{\mathrm{data}}}

\title{Interpretable Differentially Private Continual Learning with Prototype-Based Classifiers}

\newif\ifdoubleblind

\doubleblindtrue   % default anonymous submission

\author{
Yuan He$^{1}$ \quad
Talal Alrawajfeh$^{1}$ \quad
Wachirapatra Mahatubgris$^{2}$ \quad
Agil Aghasanli$^{2}$ \\
\textbf{
Mikko A. Heikkilä$^{1}$ \quad
Plamen Angelov$^{2}$ \quad
Antti Honkela$^{1}$
} \\
$^{1}$ University of Helsinki, Finland \\
$^{2}$ Lancaster University, United Kingdom \\
\texttt{\{yuan.he, talal.alrawajfeh, mikko.a.heikkila, antti.honkela\}@helsinki.fi} \\
\texttt{\{h.mahatubgris, a.aghasanli1, p.angelov\}@lancaster.ac.uk}
}
\doubleblindfalse  % final/preprint/non-anonymous version
\begin{document}

%%%%%%%%%%%%%%%%%%%%%%%%%%%%%%%%%%%%%%%%

\maketitle

\begin{abstract}
Continual learning (CL) under differential privacy (DP) involves two competing objectives: a model must learn from new tasks while avoiding catastrophic forgetting, and the training pipeline must preserve privacy. Requiring the model’s decisions to be interpretable introduces an additional competing objective. These trade-offs become particularly pronounced when no sensitive state, such as memory buffers, can be retained across tasks. We introduce a DP prototype-based CL framework built on pretrained backbones, where each class is represented by a single DP prototype and predictions are made by nearest-prototype classification in a shared embedding space. This eliminates the need to store samples while making the decision rule inherently interpretable. We control the CL trade-offs through novel DP-friendly loss functions adapted from prior CL work. On the Split-CIFAR-100 and Split-ImageNet-R benchmarks, our method achieves similar or higher accuracy than a state-of-the-art interpretable DP CL baseline while remaining competitive with a stronger but non-interpretable DP CL baseline across challenging CL settings. Finally, we introduce two complementary methods for interpreting the learned DP prototypes: one based on publicly available pretraining data and another using synthetic samples generated by a generative model.
\end{abstract}

\section{Introduction}
The objective of continual learning (CL) \citep{mccloskey1989catastrophic,Parisi2019Lifelong,de2021continual} is to learn from a sequence of new tasks, while retaining utility on earlier tasks. This becomes more challenging under differential privacy (DP)~\citep{dwork2006calibrating}. The model must preserve privacy of the sensitive task datasets and avoid catastrophic forgetting. In addition, derived sensitive information must not be retained across tasks. These competing objectives can substantially limit model utility. The current state-of-the-art in DP CL \citep{tobaben2026DPCL} uses pretrained backbones to mitigate this utility loss.

Interpretability \citep{Doshi2017Interpretability,Rudin2019Interpretability} introduces an additional challenge for DP CL, as the model must also have a decision rule that can be directly understood. Prototype-based methods \citep{Chen2019Prototype,DeLange2021Prototype,Aghasanli2025} provide a natural way to retain information about previously learned classes using vectors in the embedding space of the model. These vectors are referred to as \emph{prototypes}. A new input can then be classified according to the class associated with its nearest prototype. This contrasts with standard max-logit classifiers, where the predicted class corresponds to the largest output logit.

The method of \citet{Aghasanli2025} uses a novel combination of losses for learning and preserving prototype structure. However, these losses do not directly apply to the DP CL problem, and need to be adapted. Inspired by this idea, we introduce an interpretable DP CL framework built on pretrained backbones, where a DP prototype is released for each class in the sensitive task dataset, and then updated as necessary across future tasks. Because predictions are made in terms of similarity to released DP prototypes, the resulting classifier provides an interpretable decision rule.

\Needspace{4\baselineskip}
\paragraph{Contributions.}
\begin{enumerate}[leftmargin=*,topsep=2pt,itemsep=2pt,parsep=0pt,partopsep=0pt]
    \item Inspired by the work of \citet{Aghasanli2025}, we introduce an interpretable DP prototype-based CL framework; see \Cref{subsec:method-prototypes,subsec:dp-training,subsec:prototype-losses}.
	\item We theoretically analyse how DP perturbation affects prototype stability; see \Cref{subsec:prototype-theory}. We show that DP perturbation reduces classification stability by requiring larger inter-class separation, while stability improves with more data, weaker privacy, lower dimensionality, and fewer labels.
	\item We compare our method against two state-of-the-art DP CL methods of \citet{tobaben2026DPCL}; see \Cref{sec:experiments}. Our method outperforms the interpretable cosine classifier while remaining competitive with the non-interpretable PEFT ensemble.
    \item We present an interpretability interface for the released DP prototypes in image classification using proxy images, retrieved from a public dataset or synthesised by a generative model; see \Cref{sec:interpretability}.\looseness=-1
\end{enumerate}

\section{Related work}
\paragraph{Interpretable CL.}
Interpretable CL has been explored through both
prototype-based classifiers and models that explain predictions using
human-understandable concepts. ICICLE \citep{Rymarczyk2023ICICLEIC} introduces interpretability regularization to preserve previously learned prototypical parts and reduce changes in explanations across tasks. CIP-Net \citep{Valerio2025CIPNetCI} also adopts an exemplar-free prototype-based architecture to combine interpretable predictions with knowledge retention. Among concept-based approaches, IN2 \citep{yang2024controlling} preserves learned concepts through freezing and classifier regularization, while CONCIL \citep{Lai2024LearningNC} uses recursive updates to incrementally learn concepts and classes. Language-guided concept bottleneck models \citep{Yu2025LanguageGC} combine semantic alignment with prototype augmentation to mitigate forgetting. However, these methods do not establish DP guarantees for their learned representations or explanations.

\paragraph{DP CL.}
Prior work on DP continual learning includes replay-based methods \citep{desai2021continual} and architecture-specific approaches \citep{Lai2022LifelongDP,hassanpour2022differential}. These works primarily focus on protecting model updates, but do not consider the privacy risks from side-channels or storing samples between tasks. Side-channels \citep{Debenedetti2024SideChannel} are auxiliary components or operations outside the main model, and they can invalidate privacy guarantees. \citet{tobaben2026DPCL} showed that data-dependent output label spaces can leak private information, since the presence of a label may itself distinguish adjacent datasets.\citet{tobaben2026DPCL} further establish two strong baselines that are built on pretrained backbones. First, the PEFT ensemble uses DP-SGD to fine-tune the backbone through FiLM adapters~\citep{tobaben2023efficacy} and a zero-initialized linear classification head independently for each task, starting from the original pretrained backbone. The released models from all tasks are combined into an ensemble for prediction. The logits from the linear head are not interpretable beyond representing relative label confidence. Second, the cosine classifier sums normalized training data embeddings within each class to form prototypes. Each prototype is perturbed for privacy, and can then be used to classify new examples. Although the cosine classifier is an interpretable model, its embeddings are fixed with no further adaptation. To our knowledge, there is no existing work on interpretability in DP CL.

%\vspace{-12pt}
\section{Background}\label{sec:background}
\subsection{Class-incremental continual learning}
In the class-incremental setting \citep{Ven22ThreeTypes}, we observe a sequence of sensitive datasets
$
\gD_t = \{ (\vx_t^{(k)}, y_t^{(k)} ) \}_{k=1}^{N_t},
$
indexed by $t \in \{1,\dots,T\}$, where $\vx_t^{(k)} \in \gX$ are the features and
$
\privateclasses_t
:=
\{y_t^{(k)}\}_{k=1}^{N_t}
$
is the set of labels present in task $t$. Following \citet{tobaben2026DPCL}, we denote $\gO_t$ as the released set of task-specific labels and define
$
\gO_{1:t}:=\bigcup_{s=1}^t\gO_s.
$
This notation distinguishes $\gO_t$ from $\privateclasses_t$ to enable protection against classifier label space side-channel attacks. The objective is to learn a classifier $f_t:\gX\rightarrow\gO_{1:t}$ that adapts to the new classes while retaining performance on previous classes without access to the task labels. Each dataset $\mathcal{D}_t$ is discarded after training.

\subsection{Differential privacy}
DP provides mathematically provable privacy guarantees for releasing statistics or training models on sensitive datasets. This is achieved by ensuring that the probability of an outcome of an algorithm stays similar whether or not any single individual's record is included in the dataset.
Throughout the paper we use add/remove adjacency, i.e. $\mathcal{D} \simeq \mathcal{D}'$ if $\mathcal{D}' = \mathcal{D} \cup \{ (\mathbf{x}, y) \}$ or $\mathcal{D}' = \mathcal{D} \setminus \{ (\mathbf{x}, y) \}$.
\begin{definition}[DP; \citealt{dwork2006calibrating}]
Given an adjacency relation $\simeq$ between datasets, a randomized mechanism $\gA$ is $(\epsilon,\delta)$-DP if for any adjacent datasets $\gD \simeq \gD'$ and any measurable event $S$ in the output range of $\gA$,
$\Pr[\gA(\gD)\in S] \le e^\epsilon \Pr[\gA(\gD')\in S] + \delta$.

\end{definition}

\paragraph{Gaussian mechanism.}
Let $f$ be a vector-valued query. Denote the $\ell_2$-sensitivity as 
\(
\Delta_f = \max_{\gD \simeq \gD'} \|f(\gD)-f(\gD')\|_2
\). The Gaussian mechanism \citep{Dwork2006Gaussian} is defined by
$
\tilde{f}(\gD) = f(\gD) + \boldsymbol{\xi}$, where
$\boldsymbol{\xi} \sim \gN(\mathbf{0}, \sigma_{\text{DP}}^2 \Delta_f^2 \mI)$,
and is $(\epsilon,\delta)$-DP for an appropriate choice of $\sigma_{\text{DP}}$, which depends on $\epsilon$ and $\delta$ \citep{DBLP:conf/icml/BalleW18}.

We train with DP-SGD \citep{dp-sgd-rajkumar-2012,dp-sgd-song-2013,abadi2016deep} which clips per-sample gradients and then applies the Gaussian mechanism to their aggregated sum at each iteration, thereby producing DP model updates. Cumulative privacy loss is tracked with an accountant~\citep{koskela2020}. Following \citet{tobaben2026DPCL}, we assume that each individual appears in at most one task, and thus applying an $(\epsilon, \delta)$-DP mechanism for every task guarantees that the final classifier is $(\epsilon, \delta)$-DP, which is known as parallel composition~\citep{McSherry10ParallelComposition}.

\paragraph{DP output label spaces.}
To protect against catastrophic privacy leakage, we use the DP label release method introduced by \citet{tobaben2026DPCL} for determining the classifier output label space. Let $\gD_{t,c} = \{(\vx,y)\in \gD_t : y=c\}$ be the subset of task-$t$ examples from class $c$, then
\begin{equation}
\learnedlabels_t
=
\left\{
c \in \privateclasses_t :
|\gD_{t,c}| + Z_c > k
\right\},
\label{eq:dp-label-release}
\end{equation}
where $Z_c$ is $k$-truncated symmetric geometric
noise calibrated to $(\epsilon_{\text{label}},\delta_{\text{label}})$ \citep{DPPartitionProblemDesfontaines2022}. We set $\gO_t := \learnedlabels_t$, for each task $t$.

\section{Method}
\label{sec:method}

\subsection{Model, prototypes, and prediction}
\label{subsec:method-prototypes}
Our model consists of a pretrained backbone $\encoder_{\vtheta}: \mathcal{X} \rightarrow \mathbb{R}^{d_h}$ followed by a trainable linear projection layer $\projector_{\vphi}: \mathbb{R}^{d_{h}} \rightarrow \mathbb{R}^{d}$, so that for each input $\vx \in \mathcal{X}$, we have an embedding
$
\vz = \projector_{\vphi}(\encoder_{\vtheta}(\vx)) \in \mathbb{R}^d
$.
Following \citet{Aghasanli2025}, to have better control on the CL problem, we utilize the backbone feature space. 
Denote $\vz^{\text{pre}}(\vx) = h_{\vtheta}(\vx)$, and
$
\bar{\vz}^{\text{pre}}(\vx) = \encoder_{\vtheta}(\vx)/\lVert\encoder_{\vtheta}(\vx)\rVert_2.
$
Let $\tilde \vp_{c}^{\text{pre}(0)} = \mathbf{0}$, and for each class $c \in \gO_{1:t}$, 
\begin{equation}
\tilde{\vp}_c^{\text{pre}(t)}
=
\tilde{\vp}_c^{\text{pre}(t - 1)}
+
\sum_{(\vx,y)\in \gD_{t,c}} \bar{\vz}^{\text{pre}}(\vx)
+
\boldsymbol{\xi}_c^{(t)},
\qquad
\boldsymbol{\xi}_c^{(t)} \sim \gN(\mathbf{0}, \sigma_{\text{DP}}^2 \mI).
\label{eq:prototype-sum}
\end{equation}
Note that the prototypes are updated according to \cref{eq:prototype-sum} only if the class $c \in \mathcal{O}_t$. The final released prototype is
$
\tilde{\vp}_c^{(t)} = g_{\vphi}(\tilde{\vp}_c^{\text{pre}(t)})/\lVert g_{\vphi}(\tilde{\vp}_c^{\text{pre}(t)})\rVert_2
$, which has the same privacy guarantees as $\tilde{\vp}_c^{\text{pre}(t)}$ due to post-processing.
We use sums rather than means because under the add-remove adjacency, the class count $|\gD_{t,c}|$ is itself sensitive. If a class's examples are distributed across multiple tasks, the sum makes the prototype invariant to how those examples are distributed among the tasks.
At test time, the predicted label is the class with the highest cosine similarity:
\begin{equation}
\hat{y}
=
\arg\max_{c \in \gO_{1:t}}
\frac{\vz^\top \tilde{\vp}_c^{(t)}}{\|\vz\|_2 \|\tilde{\vp}_c^{(t)}\|_2}.
\label{eq:prediction}
\end{equation}

Freezing the backbone and adapting only the linear projection is a deliberate design choice inspired by \citet{Aghasanli2025}. It allows us to adapt the geometry of the prototype space while balancing model capacity, representation stability, and interpretability under DP constraints.

\subsection{DP-friendly losses for CL}
\label{subsec:prototype-losses}

Our loss function for adapting $\vphi$ is a weighted sum of three DP-friendly losses introduced in \cref{eq:pcl,eq:push,eq:preserve}, where $\lambda_{\mathrm{pcl}}, \lambda_{\mathrm{push}},\lambda_{\mathrm{preserve}} > 0$:
\begin{equation}
    \label{eq:total-objective}
    \mathcal{L} = \lambda_{\mathrm{pcl}} \mathcal{L}_{\mathrm{pcl}} + \lambda_{\mathrm{push}} \mathcal{L}_{\mathrm{push}}  + \lambda_{\mathrm{preserve}} \mathcal{L}_{\mathrm{preserve}}.  
\end{equation}
Our key design constraint under DP is to retain the prototype-based geometry of the classes \citep{Aghasanli2025} while avoiding sample-to-sample cross terms, as these have high sensitivity: if an individual's data is changed, it affects multiple cross terms. Moreover, we avoid using any sensitive quantity such as statistics derived from the sensitive dataset. Further details about the original non-DP versions of these losses can be found in \cref{app:details-on-dp-losses}. Let $B =\mathbb{E}[|\mathcal{B}|]$ denote the expected minibatch size,
for the DP-SGD objectives below, we normalize minibatch sums by $B$.

\paragraph{Prototype-based contrastive loss.} This loss aligns samples with their corresponding DP class prototypes. Let $\vz_i=g_{\vphi}(h_{\vtheta}(\vx_i))$, $\bar{\vz}_i=\vz_i/\|\vz_i\|_2$, and let $\tau>0$ be a temperature. If same-class features concentrate around a representative in the non-DP supervised contrastive loss in \cref{eq:supcon}, their mean can be approximated by the corresponding class prototype: $\frac{1}{|\mathcal{P}(i)|}\sum_{q \in \mathcal{P}(i)} \bar{\vz}_q
\approx \tilde{\vp}_{y_i}^{(t)}$. Replacing $\bar \vz_q$ and $\bar \vz_a$ in \cref{eq:supcon} by their corresponding released class prototypes yields the DP-friendly version of the loss:
\begin{equation}
\mathcal{L}_{\mathrm{pcl}}
=
-\frac{1}{B}\sum_{(\vx_i,y_i)\in\mathcal{B}}
\log
\frac{\exp(\bar{\vz}_i^\top \tilde{\vp}_{y_i}^{(t)}/\tau)}
{\sum_{c \in \gO_t,\,c \neq y_i}
\exp(\bar{\vz}_i^\top \tilde{\vp}_c^{(t)}/\tau)}.
\label{eq:pcl}
\end{equation}
If the denominator in \cref{eq:pcl} also included the prototype corresponding to $y_i$, the resulting classifier would have logits $
\ell_c(\vx)=\frac{1}{\tau}\bar{\vz}^{\top}\tilde{\vp}_c^{(t)}$, i.e., a bias-free linear classifier on the normalized embeddings, with the prototypes as weights. This motivates additional CL-specific losses.

\paragraph{Push-away loss.} To reduce confusion with previously released prototypes, we adapt the push-away loss of \citet{Aghasanli2025} in \cref{eq:non-dp-push-away} by removing private class statistics, and only use the released DP prototypes. Replacing the sum with a maximum over the released classes, yields
\begin{equation}
\mathcal{L}_{\mathrm{push}}
=
\frac{1}{B}\sum_{(\vx_i,y_i)\in\mathcal{B}}
\max_{c \in \gO_{1:t-1},\,c \neq y_i}
\bar{\vz}_i^\top \tilde{\vp}_c^{(t-1)}.
\label{eq:push}
\end{equation}

\paragraph{Preservation loss.} To preserve the representation geometry of previously learned classes, we adapt the cluster preservation loss of \citet{Aghasanli2025} in \cref{eq:non-dp-preserve}. Because previous-task support samples cannot be retained, we replace them with synthetic support points around each released DP pre-projection prototype using fixed radii and data-independent orthonormal directions $\vd_\ell$. The directions are generated randomly once and then used throughout all the tasks, which yields
\begin{align}
\mathcal{H}_c^{(t-1)}
&=
\left\{\tilde{\vp}_c^{\mathrm{pre}(t-1)}\right\}
\cup
\left\{\tilde{\vp}_c^{\mathrm{pre}(t-1)}\pm br\vd_\ell:
b\in\{1,2,3\},\ \ell\in\{1,\ldots,L\}\right\},\\
\mathcal{L}_{\mathrm{preserve}}
&=
\frac{1}{|\gO_{1:t-1}|}
\sum_{c\in\gO_{1:t-1}}
\widehat{\operatorname{MMD}}_{\kappa}^{\,2}
\left(
g_{\vphi^{(t-1)}}(\mathcal{H}_c^{(t-1)}),
g_{\vphi}(\mathcal{H}_c^{(t-1)})
\right),
\label{eq:preserve}
\end{align}
where $\kappa$ is the RBF kernel with bandwidth $\sigma_{\mathrm{MMD}}=1$. Because the released prototypes are DP and the directions are data-independent, constructing the supports $\mathcal{H}_c^{(t - 1)}$ is post-processing. 

\subsection{DP training}
\label{subsec:dp-training}
We freeze the backbone $h_{\vtheta}$ and train only the linear projection head $g_{\vphi}$ using DP-SGD on the task-specific dataset $\gD_t$. As summarised in Algorithm~\ref{alg:ours-training}, each task involves three private mechanisms: label release, prototype computation, and DP-SGD training. Given the privacy budgets allocated to releasing the labels, $(\epsilon_{\text{label}},\delta_{\text{label}})$ in \cref{eq:dp-label-release}, and the prototypes, $(\epsilon_{\text{proto}},\delta_{\text{proto}})$ in \cref{eq:prototype-sum}, we compose their privacy loss distributions (PLDs)~\citep{sommer2019privacy,koskela2020} and calibrate the DP-SGD noise multiplier using binary search to meet the target \((\epsilon,\delta)\) budget; see Appendix~\ref{app:pld_composition}. The final classifier is $(\epsilon,\delta)$-DP by parallel composition \citep{McSherry10ParallelComposition}.

We use hyperparameter optimization (HPO) to ensure a fair comparison between methods and isolate the effect of hyperparameter choices. This is important in a benchmark setting, where a potentially stronger method could appear worse due to suboptimal hyperparameters. We apply HPO consistently across methods, but do not account for its additional privacy cost. Prior empirical work suggests that HPO introduces limited additional vulnerability to membership inference attacks~\citep{Prahdan2025Hyperparameters}. However, this empirical observation does not establish a formal DP guarantee, and our reported privacy budgets exclude the cost of HPO.

The privacy accounting does not depend on private class counts.
The minimum class count $n_{\min}$ used to determine an upper bound on the label-release budget fraction is publicly available benchmark information Appendix~\ref{sec:label_release_fraction}),
and therefore introduces no additional privacy cost.
The actual private class counts are accessed only within the DP label-release mechanism in \cref{eq:dp-label-release}, whose privacy loss is included in our PLD accounting.

\subsection{\texorpdfstring{Prototype stability and continual adaptation}{Prototype stability and continual adaptation}}
\label{subsec:prototype-theory}
We give a conceptual analysis of how the Gaussian perturbation in \Cref{eq:prototype-sum} affects classification, which we refer to as stability; proofs are in Appendix~\ref{app:prototype-proofs}. For simplicity, we assume that each class appears in a single task. For the following, assume we are given a privacy budget $(\epsilon_{\mathrm{proto}},\delta_{\mathrm{proto}})$, and the released set of labels $\gO_{1:t}$.
For each $c\in\gO_{1:t}$, let $\vu_c^{(t)}\in\mathbb{R}^{d_h}$ be its unperturbed pre-projection sum and
$\tilde{\vu}_c^{(t)}=\vu_c^{(t)}+\boldsymbol{\xi}_c^{(t)}$, where $\boldsymbol{\xi}_c^{(t)}\sim\gN(\mathbf{0},\sigma_{\mathrm{DP}}^2\mI_{d_h})$. The sensitivity $\Delta_f = 1$ because $\| \bar{\vz}^{\text{pre}}(\vx) \|_2 = 1$ in \cref{eq:prototype-sum}.
The non-DP and DP prototypes are
$\vp_c^{(t)}
=
g_{\vphi}(\vu_c^{(t)})/\|g_{\vphi}(\vu_c^{(t)})\|_2$, and $
\tilde{\vp}_c^{(t)}
=
g_{\vphi}(\tilde{\vu}_c^{(t)}) / \|g_{\vphi}(\tilde{\vu}_c^{(t)})\|_2$.
For a unit embedding vector $\bar{\vz}$ with label $y$, define
\begin{equation}
\gamma_t
=
\max_{c\in\gO_{1:t}}
\|\tilde{\vp}_c^{(t)}-\vp_c^{(t)}\|_2,
\qquad
m_t(\bar{\vz})
=
\bar{\vz}^{\top}\vp_y^{(t)}
-
\max_{j\in\gO_{1:t}\setminus\{y\}}
\bar{\vz}^{\top}\vp_j^{(t)},
\label{eq:nonprivate-margin}
\end{equation}
and let $\tilde{m}_t(\bar{\vz})$ be the analogous margin. A margin is the difference between an input's cosine similarity to its correct class prototype and its highest cosine similarity to any competing prototype.

\begin{theorem}
\label{thm:dp-perturbation}
For every unit-norm feature vector $\bar{\vz}$,
$\tilde{m}_t(\bar{\vz})
\ge
m_t(\bar{\vz})-2\gamma_t$.
Hence, if $m_t(\bar{\vz})>2\gamma_t$, the DP and non-private cosine classifiers both predict $y$.
\end{theorem}
DP noise can make the correct prototype less similar to the query and a competing prototype more similar to it. If the non-private margin exceeds $2\gamma_t$, the correct class remains the most similar.
\begin{theorem}
\label{thm:high-prob-classification}
Let $|\gO_{1:t}| \geq 2$ and, for $\alpha\in(0,1)$, set
$r_\alpha = \sigma_{\mathrm{DP}} \left(\sqrt{d_h}+\sqrt{2\log(|\gO_{1:t}|/\alpha)}\right)$.
With probability at least $1-\alpha$, if $\|\mW_{\vphi}\|_{\mathrm{op}}r_\alpha < \|\mW_{\vphi}\vu_c^{(t)}\|_2$ for every $c\in\gO_{1:t}$,
then every example satisfying
\begin{equation}
m_t(\bar{\vz}) > 4 r_\alpha \|\mW_{\vphi}\|_{\mathrm{op}} \max_{c\in\gO_{1:t}}  (\|\mW_{\vphi}\vu_c^{(t)}\|_2)^{-1}
\label{eq:classification-condition}
\end{equation}
is classified as $y$ by both the DP and non-private cosine classifiers.
\end{theorem}
Thus, looking at $r_\alpha$ defined in \cref{thm:high-prob-classification} and the right-hand side of the inequality in \cref{eq:classification-condition}, stability improves with weaker privacy, lower dimensionality, and smaller output label space size; and larger projected class sums (more informative data).

\paragraph{Continual adaptation.}
In Appendix~\ref{app:continual-geometry}, we examine how the classification margins of previously learned classes evolve, from the initialization of the linear projection as a Gaussian random projection to its updates across successive tasks.
For initialization, \Cref{thm:initial-geometry} shows that a Gaussian random projection with sufficiently large output dimension approximately preserves classification margins.
To understand representation drift, \Cref{thm:adaptive-margin} shows how small updates to the projection matrix affect classification margins by changing both embeddings and prototypes.
To account for privacy noise, \Cref{thm:adaptive-dpsgd-margin} extends this analysis to DP-SGD, separating the effects of clipped gradients and privacy noise.
Finally, across successive tasks, \Cref{thm:adaptive-task-margin} bounds accumulated margin changes and provides conditions under which predictions among previously learned classes remain correct.

Privacy noise can increase or decrease classification margins, even changing representations that would otherwise remain unchanged by the learning gradients.
Our analysis provides sufficient conditions for preserving old-class predictions, but does not guarantee that training avoids catastrophic forgetting or that newly introduced classes leave old predictions unchanged (Appendix~\ref{app:theory-scope}).
These results also explain the complementary roles of our losses in \Cref{subsec:prototype-losses}: PCL and push-away encourage separation from competing prototypes, while preservation uses synthetic support points to limit changes to old-class representations.

\subsection{Visualizing DP prototypes}
\label{subsec:visualizing-prototypes}
We consider image classification, where the encoder is a pretrained vision backbone. The DP prototypes $\tilde{\boldsymbol{p}}_c$ live in the embedding space defined by the frozen backbone $h_{\vtheta}$ and the learned projection $g_{\vphi}$, and are not themselves images. To make them interpretable, we propose two complementary methods that turn a prototype into a picture, which we call a \emph{proxy}. We write $\bar{\boldsymbol{z}}(x)$ for the normalized embedding of an image $x$ in this space. Throughout, a proxy is chosen by its similarity to its own prototype alone, as it should be the image closest to the prototype, and this choice requires no knowledge of prototypes yet to be released.

\paragraph{Public Proxy.} Following \citet{kangin2024unsupervised}, we represent each prototype by its nearest real image, taken from a publicly available $\mathcal{D}_{\text{pub}}$ dataset. For each class $c$, we select the public image whose embedding is closest to the prototype,
$x^{\text{pub}}_c = \arg\max_{x \in \mathcal{D}_{\text{pub}}} \bar{\boldsymbol{z}}(x)^\top \tilde{\boldsymbol{p}}_c$.

\paragraph{Generated Proxy.} Our second method aims to visualize the prototypes using an image-conditioned diffusion model (ICDM), that is trained to generate new images given an embedding of an existing image \citep{ramesh2022hierarchical,ye2023ip}.  In our setting, the conditioning input is not an image embedding but a class prototype. Denote the ICDM encoder by $\psi$. Given a public image $x \in \gD_{\text{pub}}$, we generally have $\dim(\psi(x))=d_{ICDM} \not= d= \dim(g_{\phi}(h_{\theta}(x)))$. We therefore fit a translator $B:\mathbb{R}^{d} \rightarrow \mathbb{R}^{d_{ICDM}}$ on the public images s.t. $B(\bar{\boldsymbol{z}}(x)) \approx \bar{\boldsymbol{z}}_\psi(x)$  (see Appendix~\ref{app:translator} for details). The diffusion model $\mathcal{G}$ is then conditioned on the translated prototype to draw $n$ candidates with random seeds,
$x_c^{(i)} = \mathcal{G}\big(B(\tilde{\boldsymbol{p}}_c)\big)$, where $i = 1, \dots, n$, 
and keep the one whose embedding is closest to the prototype in the classifier's own space:
$x^{\text{gen}}_c = \arg\max_{i \in \{1, \dots,n\}} \bar{\boldsymbol{z}}(x_c^{(i)})^\top \tilde{\boldsymbol{p}}_c$.

\paragraph{Gated combination.} Although both proxies produce a usable image for most classes, they can fail for different reasons. The public proxy is bounded by the coverage of the public dataset and the generated proxy by how well the prototype decodes. We therefore use the public proxy by default and fall back to the generated proxy when the nearest public image is far from the prototype, that is, when
$
\bar{\boldsymbol{z}}(x^{\text{pub}}_c)^\top\tilde{\boldsymbol{p}}_c < s_{\min} 
$ 
for some cut-off value $s_{\min}$.

\paragraph{Proxy self-consistency.} To assess a proxy $x_c\in\{x_c^{\text{pub}},x_c^{\text{gen}}\}$, we pass it through the classifier and compare its latent embedding with all released prototypes. The proxy is correct if it is assigned to class $c$, equivalently if its margin is positive,
$
m(x_c) =\bar{\boldsymbol{z}}(x_c)^\top \tilde{\boldsymbol{p}}_c - \max_{j \neq c} \bar{\boldsymbol{z}}(x_c)^\top \tilde{\boldsymbol{p}}_j > 0
$.
In contrast to the selection, this criterion accounts for all other prototypes. We used the proportion of correct proxies as the self-consistency measure (more in Appendix~\ref{app:evaluation_metrics}).

\section{Experiments}\label{sec:experiments}

We begin by outlining the experimental setup and implementation details, then evaluate the proposed method in the disjoint (Section~\ref{sec:disjoint_results}) and blurry (Section~\ref{sec:blurry_results}) class-incremental settings. Finally, we analyse the interpretability of the learned prototypes in Section~\ref{sec:interpretability}.

\subsection{Experimental setup}

\paragraph{Datasets.} We use two CL benchmarks: Split-CIFAR-100 with 10 tasks and 10 classes per task~\citep{krizhevsky2009learning} and Split-ImageNet-R with 10 tasks and 20 classes per task~\citep{hendrycks2021many,wang2022dualprompt}. For the interpretability interface, we use ImageNet-1k as public data~\citep{russakovsky2015imagenet}.

\paragraph{Continual learning settings.} We consider both disjoint and blurry class-incremental learning settings. In the disjoint setting, classes are separated across tasks, such that all examples of each class are contained within a single task. In the blurry setting, examples of some classes are distributed across multiple tasks, resulting in less clearly separated task boundaries and a more realistic continual learning scenario.

\paragraph{Privacy setting.} We report privacy in terms of $(\epsilon, \delta)$-DP with add/remove adjacency. Moreover, we assume that each individual's data appears in at most one task which corresponds to parallel composition across tasks (see Section~\ref{sec:background}). All methods are evaluated at $\epsilon \in \{1,8\}$ with $\delta=10^{-5}$. 

\paragraph{Baselines.} We evaluate the performance of the proposed method against the following baselines:
\begin{itemize}[leftmargin=*,topsep=2pt,itemsep=2pt]
    \item \textbf{Cosine classifier}~\citep{tobaben2026DPCL} forms private cumulative per-class feature sums and classifies inputs by cosine similarity to these representations.
    \item \textbf{PEFT ensemble}~\citep{tobaben2026DPCL} fine-tunes a separate task-specific model with DP-SGD, using FiLM adapters, and predicts using the maximum logit across all models learned so far.
    \item \textbf{Naive baseline}: a single pretrained model is sequentially fine-tuned across all tasks with DP-SGD. This serves as a lower bound, as no mechanisms are applied to mitigate catastrophic forgetting.
    \item \textbf{Non-CL Baseline}: a single pretrained model is fine-tuned using DP-SGD on the full dataset without task splits, showing the cost of DP training in the absence of continual learning.
\end{itemize}

\paragraph{Evaluation metrics.} Following~\citet{tobaben2026DPCL}, we evaluate continual-learning performance using average accuracy (AA) and the forgetting measure
(FM)~\citep{chaudhry2018riemannian}. AA summarizes classification
performance over the tasks learned so far, and FM quantifies the
degradation in performance on previously learned tasks. Formal
definitions are provided in Appendix~\ref{app:evaluation_metrics}.

All experiments are repeated over five independent runs, using different data splits, DP noise, and hyperparameter optimization. We report the median (measured on the final task) across the five runs, together with the minimum and maximum.

We further report self-consistency and fidelity (LLM judge) for the interpretability interface, the latter against labels annotated by an LLM \citep{anthropic2026sonnet}. Formal definitions and the annotation protocol are provided in Appendix~\ref{app:evaluation_metrics}.

\paragraph{Implementation details.}

Following prior work~\citep{tobaben2026DPCL}, we utilize a ViT-Base-16 network~\citep{dosovitskiy2020image} pretrained on the ImageNet21K dataset~\citep{russakovsky2015imagenet}. We assume that the pretraining data is public, while the task datasets $\gD_t$ are sensitive and thus require protection via DP. For our method, the pretrained backbone is kept frozen, and a trainable linear projection maps the backbone representations from 768 dimensions to a 512-dimensional latent space, as described in~\cref{subsec:dp-training}.

We optimise the trainable linear projection using DP-Adam \citep{DBLP:journals/corr/KingmaB14}. 

Following the hyperparameter tuning protocol of
\citet{tobaben2026DPCL},

hyperparameter optimisation is performed on the first task only, using Optuna~\citep{optuna} with the Gaussian-process sampler~\citep{GPSampler} for 50 iterations. The hyperparameter search spaces and optimization protocol are provided in Appendix~\ref{app:hyperparameter-tuning}.

For the interpretability interface, we use the Split-CIFAR-100 model ($\epsilon = 8$) and its latent space for both proxies. The generated proxy uses SDXL~\citep{podell2024sdxl} with IP-Adapter~\citep{ye2023ip} as the decoder, which lets it take an image embedding in place of text, and the adapter's image encoder CLIP ViT-H~\citep{Radford2021clip} is $\psi$. All three have been pretrained on public image-text data~\citep{schuhmann2022laion} and used as released. Between the two spaces, the translator $B$ is a two-layer MLP trained on the public dataset (more details in Appendix~\ref{app:translator}). For generation, we draw $n = 4$ candidates per class (see Appendix~\ref{app:gen_candidates} for details).

\subsection{Disjoint class-incremental setting results}\label{sec:disjoint_results}

\begin{figure}[t]
    \centering
    \includegraphics
    {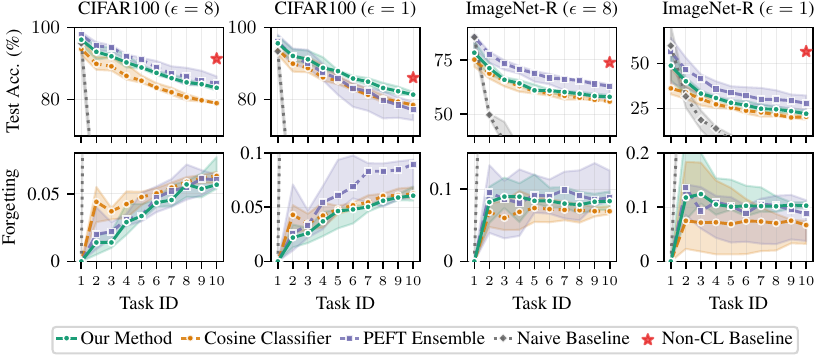}
    \vspace{-2mm}
    \caption{
        Test accuracy and forgetting measure across the ten tasks in the disjoint setting on Split-CIFAR-100 and Split-ImageNet-R for $\epsilon\in\{1,8\}$: our method outperforms the cosine classifier and remains competitive with the PEFT ensemble on Split-CIFAR-100. On Split-ImageNet-R, it performs comparably to the cosine classifier, while the PEFT ensemble achieves the highest accuracy. It also generally achieves the lowest forgetting on Split-CIFAR-100 and comparable forgetting on Split-ImageNet-R. We report the median test accuracy and forgetting measure per task. The error bars indicate the minimum and maximum values over five repeats with different data splits, with $\delta=10^{-5}$. Results for the cosine classifier, Naive, and Non-CL baselines are from the original experimental runs of~\citet{tobaben2026DPCL}.
    }
    \label{fig:disjoint_accuracy}
\end{figure}

We first consider the conventional disjoint class-incremental setting, where each class appears in a single task and does not reappear later~\citep{koh2022,moon2023}. We present the test accuracy and forgetting results for Split-CIFAR-100
and Split-ImageNet-R under $\epsilon\in\{1,8\}$ in Figure~\ref{fig:disjoint_accuracy}.

Our method improves over the cosine classifier on Split-CIFAR-100 and remains competitive with the PEFT ensemble, even outperforming it at $\epsilon=1$. On Split-ImageNet-R, our method performs on par with the cosine classifier, while the PEFT ensemble achieves the highest accuracy, highlighting a utility--interpretability trade-off. The larger performance drop on Split-ImageNet-R at $\epsilon=1$ across all methods further suggests that this setting is particularly challenging under stronger privacy constraints.

For forgetting, our method generally performs best on Split-CIFAR-100 and remains comparable on Split-ImageNet-R. The cosine classifier shows lower forgetting on Split-ImageNet-R at $\epsilon=1$, but also substantially lower accuracy, so forgetting should be interpreted jointly with task performance. The Naive baseline exhibits severe catastrophic forgetting, which illustrates the need for an explicit continual-learning mechanism.

To assess the stability-plasticity trade-off, we evaluate accuracy on new and previously learned classes. Our method generally outperforms the cosine classifier and performs competitively with the PEFT ensemble on Split-CIFAR-100, with smaller gains on Split-ImageNet-R (Appendix~\ref{app:stability_plasticity}). We also compare with non-private CL methods, CODA-Prompt~\citep{coda-prompt} and InfLoRA~\citep{inflora}. Our method achieves comparable accuracy on Split-CIFAR-100 but shows a larger gap on Split-ImageNet-R, while providing DP guarantees (Appendix~\ref{app:non_dp_comparison}).

We further evaluate longer task sequences using Split-CIFAR-100 with 20 tasks (5 classes per task) at $\epsilon=8$. Our method achieves higher accuracy and lower forgetting than both baselines. While per-task training time increases with the number of learned classes, memory usage remains relatively stable, with lower retained inference memory than the PEFT ensemble. Detailed results are provided in Appendix~\ref{app:longer_tasks}.

\subsection{Blurry class-incremental setting results}\label{sec:blurry_results}
We next consider blurry class-incremental settings, where examples from some classes may appear across multiple tasks. We evaluate both i-Blurry~\citep{koh2022} and
Si-Blurry~\citep{moon2023}. For i-Blurry, we use 50\% disjoint classes and a full blurry sample ratio of 100\%. Si-Blurry further introduces stochastic variation in class composition across tasks, resulting in a more imbalanced and dynamic data stream. 

\begin{figure}[t]
    \centering
    \vspace{-5mm}
    \includegraphics{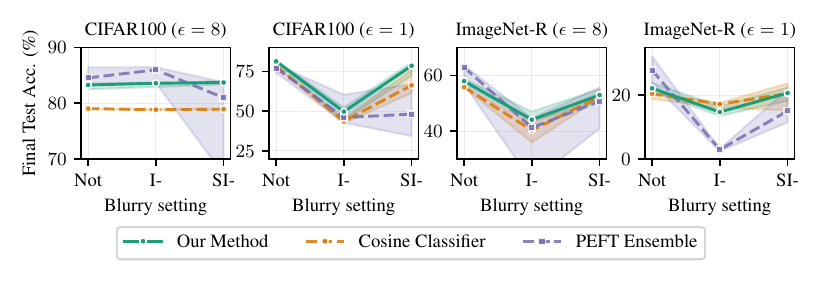}
    \vspace{-10mm}
    \caption{
        Final test accuracy under the Not-Blurry, i-Blurry, and Si-Blurry settings on Split-CIFAR-100 and Split-ImageNet-R for $\epsilon\in\{1,8\}$: our method remains comparatively robust across increasingly blurry settings and is competitive with the cosine classifier, while PEFT ensemble shows greater sensitivity to blurriness. Results are the median over five repeats at $\delta=10^{-5}$ with the error bars showing min and max seed. For Split-CIFAR-100 under i-Blurry, PEFT ensemble results are from the original experimental runs of~\citet{tobaben2026DPCL}. All other results are obtained from our own runs.
    }
    \label{fig:blurry_acc}
\end{figure}

\begin{figure}[t]
    % \vspace{-5mm}
    \centering
    \includegraphics[width=\textwidth]{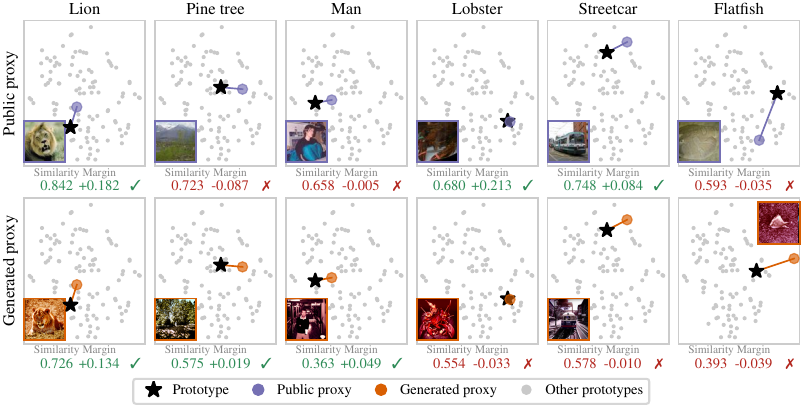}
    \vspace{-5mm}
    \caption{
        Public and generated proxies for six Split-CIFAR-100 prototypes, projected with Bi-RSNE \citep{aghasanli2025rsne}. Both rows lie in the classifier's space. Numbers give the similarity of the proxy to its own prototype and its margin over the closest other prototype, with a tick (green) when the proxy is correct and a cross (red) otherwise.
    }
    \label{fig:plotting_ii}
    \vspace{-5mm}
\end{figure}

Figure~\ref{fig:blurry_acc} compares our method with the cosine classifier and PEFT ensemble in the Not-Blurry, i-Blurry, and Si-Blurry settings. Our method outperforms the cosine classifier in most blurry configurations and remains comparatively robust as blurriness increases. Both prototype-based methods aggregate information at the class level, which makes them less sensitive to how examples are distributed across tasks, although their performance still depends on which labels are privately released. The PEFT ensemble is more sensitive to the task-wise data distribution, especially in the Si-Blurry, where different ensemble members are trained on substantially different amounts of data.

\subsection{Domain-incremental setting results}

To evaluate robustness under distribution shifts, we conducted domain-incremental learning experiments on CORe50 with 11 sequential tasks at $\epsilon=8$. Our method generally outperforms the cosine classifier in earlier tasks and achieves comparable accuracy in later tasks, while the PEFT ensemble consistently achieves the highest accuracy. These results suggest that our method remains competitive under domain shifts. Detailed results are provided in Appendix~\ref{app:domain_incremental}.

\subsection{Interpretability interface results}
\label{sec:interpretability}
\begin{table}[H]
\centering
\caption{
Self-consistency across all 100 classes on Split-CIFAR-100 ($\epsilon=8$).
}
\label{tab:table_proxies_score}
\renewcommand{\arraystretch}{1.15}
\begin{tabular}{lcc}
\toprule
Proxy & Classes switched & Self-consistency (\%) \\
\midrule
Public                  & -   & 92 \\
Generated               & - & 92 \\
Gated ($s_{\min}=0.70$) & 25  & 92 \\
Gated ($s_{\min}=0.73$) & 46  & 95 \\
Gated ($s_{\min}=0.75$) & 60  & 93 \\
\bottomrule
% \vspace{-5mm}
\end{tabular}
\end{table}

The interface visualises each prototype with either the closest image in the public pool or a synthetic image conditioned on the prototype. Both methods are DP post-processing (Section~\ref{subsec:visualizing-prototypes}). The gate switches to the generated image when the public image's similarity to its prototype falls below $s_{\min}$.

In Figure~\ref{fig:plotting_ii}, the public \emph{pine tree} proxy has a similarity of $0.723$ to its prototype, but \emph{mountain} is closer (margin $-0.087$). The generated proxy has lower similarity ($0.575$) yet is classified as \emph{pine tree} (margin $0.019$). Appendix~\ref{app:eval_failures} analyses these and all other failure cases. 

\textbf{Self-consistency.} We check whether the classifier assigns each class's selected image to that class. The measurement follows the nearest-prototype rule over all classes. Both standalone methods score 92\%. At $s_{\min}=0.73$, the gate selects generated images for 46 classes and public images for 54. Self-consistency across all 100 images is 95\% (Table~\ref{tab:table_proxies_score}). Of the 54 public images, 53 are scorable and 51 pass fidelity (Table~\ref{tab:fid_public_proxy}). At $s_{\min}=0.75$, fidelity rises on a smaller subset and self-consistency falls to 93\% (Tables~\ref{tab:fid_public_proxy} and~\ref{tab:table_proxies_score}). For more details, see
  Appendix~\ref{app:fid_public_prox}.

\textbf{Fidelity (LLM judge).} The nearest-prototype rule always assigns a class, even to an ambiguous image or one depicting none of the target classes. Fidelity checks whether the LLM gives the public proxy its intended label. A label counts if at least three of the five LLM runs assign it to the same image. A class is scorable if its label appears anywhere in the public pool (96 of 100 classes).

\begin{table}[H]
  \centering
  \caption{LLM-judged fidelity on Split-CIFAR-100 ($\epsilon=8$). We score classes that use a public proxy and have an LLM label somewhere in the public pool. The fraction shows how many also have that label on their proxy.}
  \label{tab:fid_public_proxy}
  \renewcommand{\arraystretch}{1.15}
  \begin{tabular}{lcc}
  \toprule
  Proxy & Classes switched & Fidelity (LLM judge)  \\
  \midrule
  Public & -- & 78/96 (81.25\%)\\
  Gated ($s_{\min}=0.70$) & 25 & 64/73 (87.7\%)\\
  Gated ($s_{\min}=0.73$) & 46 & 51/53 (96.2\%)\\
  Gated ($s_{\min}=0.75$) & 60 & 39/40 (97.5\%)\\
  \bottomrule
  \end{tabular}
  \end{table}

In the first row (\emph{Public} row) of Table~\ref{tab:fid_public_proxy}, each class uses its nearest public image. The LLM gives the intended label for 78 of 96 scorable classes (81.25\%) and 39 of 40 at $s_{\min}=0.75$ (97.5\%). For 12 of the 96 classes in the \emph{Public} row, the classifier predicts the intended class, which is absent from the image's LLM labels (Table~\ref{tab:fid_fail}, see Appendix~\ref{app:fid_public_prox} for full details). For the \emph{can} proxy, the LLM lists \emph{bottle} but no \emph{can}.

\section{Conclusion and Discussion}

We introduced an interpretable differentially private continual learning framework based on class prototypes. Our method freezes the pretrained backbone and continually adapts a linear projection to new tasks using three prototype-based losses: prototype-contrastive, push-away, and preservation losses. Across disjoint and blurry continual-learning settings on Split-CIFAR-100 and Split-ImageNet-R, our method outperforms or is on par with the interpretable Cosine Classifier, while remaining competitive with the stronger but non-interpretable PEFT Ensemble in several settings. We further provide an interface for interpreting the learned private prototypes using public and synthetic examples. 

Our interpretability interface assumes access to suitable public data and optionally a generative model. However, the annotation that checks the public examples is made by LLM and covers retrieved images only. Generated images were evaluated only for self-consistency. Checking whether they depict the intended class requires separate annotations, which we leave to future work.

Another limitation is that our method adapts only a linear
projection while keeping the pretrained backbone frozen,
which restricts its ability to learn new representations.
Extending the framework to parameter-efficient backbone
adaptation while preserving DP guarantees and prototype-based interpretability is a promising direction for future work.
An important open question is whether stronger, end-to-end
theoretical guarantees can be established that connect the
training dynamics to the preservation of previously learned
classes, including their separation from newly introduced classes.

Extending interpretable DP continual learning beyond computer vision and replacing the translator with a generative model that shares the classifier's encoder remain an important direction for future work. 
More broadly, our results highlight the difficulty of jointly achieving privacy, continual adaptation, and interpretability, and motivate further development of methods that balance these objectives.

\ifdoubleblind
% do nothing if double blind
\else % add acknowledgements if not double blind
\section*{Acknowledgments}
This work was supported by the Research Council of Finland (Finnish Center for Artificial Intelligence, FCAI, Grant 356499 and Grant 359111), the Strategic Research Council at the Research Council of Finland (Grant 358247), and the European Union (European Lighthouse on Secure and Safe AI, ELSA, Project 101070617).
Views and opinions expressed are however those of the author(s) only and do not necessarily reflect those of the European Union or the European Commission.
Neither the European Union nor the granting authority can be held responsible for them. This work has been performed using resources provided by the CSC– IT Center for Science, Finland (Projects 2003275 \& 462001244).
We also acknowledge CSC for access to the LUMI supercomputer, owned by the EuroHPC Joint Undertaking, hosted by CSC (Finland) and the LUMI consortium.
The authors acknowledge the research environment provided by ELLIS Institute Finland.
We also thank Joonas Jälkö for proposing the Gaussian random projection initialisation and for insightful discussions, and Linzh Zhao for valuable discussions throughout the project.
\fi

%%%%%%%%%%%%%%%%%%%%%%%%%%%%%%%%%%%%%%%%

\bibliography{references}
\bibliographystyle{abbrvnat}

%%%%%%%%%%%%%%%%%%%%%%%%%%%%%%%%%%%%%%%%

\appendix

\counterwithin*{figure}{part}
\stepcounter{part}
\renewcommand{\thefigure}{A\arabic{figure}}
\setcounter{figure}{0}
\counterwithin*{table}{part}
\stepcounter{part}
\renewcommand{\thetable}{A\arabic{table}}
\setcounter{table}{0}

\section{Original losses adapted for our method}\label{app:details-on-dp-losses}
\paragraph{Non-DP supervised contrastive loss}
\citep{KhoslaContrastiveLoss2020,Aghasanli2025}. Let
$\mathcal{B}=\{(\vx_i,y_i)\}_{i=1}^{N}$ be a minibatch of $N$ examples, and let
$\bar{\vz}_i=\vz_i/\|\vz_i\|_2$ denote the normalized representation of input $\vx_i$.
For each anchor sample $(\vx_i,y_i)$, define
\begin{equation}
    \mathcal{A}(i)=\{1,\ldots,N\}\setminus\{i\}
\end{equation}
as the set of indices of all other minibatch samples, and 
\begin{equation}
    \mathcal{P}(i)=\{q\in\mathcal{A}(i):y_q=y_i\}
\end{equation} 
as the set of indices of positive samples sharing the same label as the anchor. The non-DP supervised contrastive loss which our loss in \cref{eq:pcl} is based on is given by
\begin{equation}
\mathcal{L}_{\mathrm{supcon}}
=
-\frac{1}{N}
\sum_{i=1}^N
\frac{1}{|\mathcal{P}(i)|}
\sum_{q \in \mathcal{P}(i)}
\log
\frac{\exp(\bar{\vz}_i^\top \bar{\vz}_q/\tau)}
{\sum_{a \in \mathcal{A}(i)} \exp(\bar{\vz}_i^\top \bar{\vz}_a/\tau)}.
\label{eq:supcon}
\end{equation}

\paragraph{Non-DP push-away loss} \citep{Aghasanli2025}. For each class $c$, the mean of the class representations is given by
\begin{equation}
\pmb{\mu}_c
=
\frac{1}{|\gD_c|}
\sum_{(\vx,y)\in\gD_c}
\bar{\vz}(\vx).
\end{equation}
The push-away loss is defined as
\begin{equation}
\label{eq:non-dp-push-away}
\mathcal{L}_{\mathrm{push}}
=
\frac{1}{N}
\sum_{i = 1}^{N}
\sum_{j = 1}^{C_{\text{prev}}}
\frac{
\bar{\vz}_i^\top \pmb{\mu}_j
}{
(1-\sigma_j)\tau_{\mathrm{push}}
}.
\end{equation}
Here, $C_\text{prev}$ denotes the number of labels from earlier tasks, $\sigma_j$ denotes the standard deviation of the latent representations of the $j$-th class, and $\tau_{\mathrm{push}}$ is a hyperparameter that scales the similarity scores. 

\paragraph{Non-DP cluster preservation loss}
\citep{Aghasanli2025}. The idea is to preserve previously learned cluster structure using stored prototypes and support samples. After learning a task, clusters are formed in the latent space, and the sample whose latent representation is closest to each cluster centre is selected as its prototype. For each cluster, additional target points are constructed as
$\pmb{\mu}_k \pm b\sigma_{k,\ell}$, for $b\in\{1,2,3\}$,
along informative latent dimensions $\ell$, where $\pmb{\mu}_k$ is the centre of cluster $k$ and $\sigma_{k,\ell}$ is its standard deviation along dimension $\ell$. For each target point, the training sample whose latent representation is closest to it is selected as a support sample. For both the prototype and support samples, their pre-projection representations and corresponding latent representations are stored.

Let $\mathbf{Z}_{\mathrm{old}}$ denote the stored latent representations of the prototypes and support samples, and let $\mathbf{Z}_{\mathrm{new}}$ denote the latent representations obtained by passing their stored pre-projection representations through the updated projection. The preservation loss is
\begin{equation}
\mathcal{L}_{\mathrm{preserve}}
=
\operatorname{MMD}^{2}
\left(
\mathbf{Z}_{\mathrm{old}},
\mathbf{Z}_{\mathrm{new}}
\right).
\label{eq:non-dp-preserve}
\end{equation}

\section{Proofs for prototype stability theory}
\label{app:prototype-proofs}

\begin{proof}[Proof of \Cref{thm:dp-perturbation}]
Fix any unit-norm feature vector $\bar{\vz}$. For every $j\in\gO_{1:t}$,
\begin{equation}
\left|
\bar{\vz}^{\top}\tilde{\vp}_j^{(t)}
-
\bar{\vz}^{\top}\vp_j^{(t)}
\right|
\le
\|\bar{\vz}\|_2
\|\tilde{\vp}_j^{(t)}-\vp_j^{(t)}\|_2
\le
\gamma_t,
\end{equation}
where the first inequality is Cauchy--Schwarz and the second follows from the definition of $\gamma_t$. Therefore,
\begin{equation}
\bar{\vz}^{\top}\tilde{\vp}_y^{(t)}
\ge
\bar{\vz}^{\top}\vp_y^{(t)}-\gamma_t
\end{equation}
and, for every $j\neq y$,
\begin{equation}
\bar{\vz}^{\top}\tilde{\vp}_j^{(t)}
\le
\bar{\vz}^{\top}\vp_j^{(t)}+\gamma_t.
\end{equation}
It follows that
\begin{equation}
\begin{aligned}
\tilde{m}_t(\bar{\vz})
&=
\bar{\vz}^{\top}\tilde{\vp}_y^{(t)}
-
\max_{j\in\gO_{1:t}\setminus\{y\}}
\bar{\vz}^{\top}\tilde{\vp}_j^{(t)}
\\
&\ge
\bar{\vz}^{\top}\vp_y^{(t)}
-
\max_{j\in\gO_{1:t}\setminus\{y\}}
\bar{\vz}^{\top}\vp_j^{(t)}
-2\gamma_t
\\
&=
m_t(\bar{\vz})-2\gamma_t.
\end{aligned}
\end{equation}
If $m_t(\bar{\vz})>2\gamma_t$, then $\tilde{m}_t(\bar{\vz})>0$. Moreover, $m_t(\bar{\vz})>0$. Thus, both classifiers predict $y$.
\end{proof}

\begin{lemma}
\label{lem:projected-prototype}
Let $\va\neq\mathbf{0}$ and $\tilde{\va}=\va+\ve$, and define
\begin{equation}
\vp=\frac{\va}{\|\va\|_2},
\qquad
\tilde{\vp}=\frac{\tilde{\va}}{\|\tilde{\va}\|_2}.
\end{equation}
If $\rho=\|\ve\|_2/\|\va\|_2<1$, then
\begin{equation}
\vp^\top\tilde{\vp}
\ge
\frac{1-\rho}{1+\rho},
\qquad
\|\tilde{\vp}-\vp\|_2
\le
2\rho.
\end{equation}
\end{lemma}

\begin{proof}
First, the reverse triangle inequality gives
\begin{equation}
\|\tilde{\va}\|_2
\ge \|\va\|_2-\|\ve\|_2
=(1-\rho)\|\va\|_2>0,
\end{equation}
so $\tilde{\vp}$ is well defined. Next, Cauchy--Schwarz and the triangle inequality give, respectively,
\begin{equation}
\va^\top\tilde{\va}
=\|\va\|_2^2+\va^\top\ve
\ge (1-\rho)\|\va\|_2^2,
\qquad
\|\tilde{\va}\|_2\le(1+\rho)\|\va\|_2.
\end{equation}
Substituting these bounds into the cosine similarity yields
\begin{equation}
\vp^\top\tilde{\vp}
=
\frac{\va^\top\tilde{\va}}{\|\va\|_2\|\tilde{\va}\|_2}
\ge
\frac{1-\rho}{1+\rho},
\end{equation}
where the numerator lower bound is positive because $\rho<1$.

For the distance bound, add and subtract $\tilde{\va}/\|\va\|_2$ and apply the triangle inequality:
\begin{equation}
\begin{aligned}
\|\tilde{\vp}-\vp\|_2
&=
\left\|
\frac{\tilde{\va}}{\|\tilde{\va}\|_2}
-
\frac{\va}{\|\va\|_2}
\right\|_2
\\
&\le
\left\|
\frac{\tilde{\va}}{\|\tilde{\va}\|_2}
-
\frac{\tilde{\va}}{\|\va\|_2}
\right\|_2
+
\frac{\|\tilde{\va}-\va\|_2}{\|\va\|_2}
\\
&=
\frac{\left|\|\va\|_2-\|\tilde{\va}\|_2\right|}{\|\va\|_2}
+\frac{\|\ve\|_2}{\|\va\|_2}.
\end{aligned}
\end{equation}
Finally, $|\|\tilde{\va}\|_2-\|\va\|_2|\le\|\tilde{\va}-\va\|_2=\|\ve\|_2$ by the reverse triangle inequality. Each term in the last display is therefore at most $\rho$, proving $\|\tilde{\vp}-\vp\|_2\le2\rho$.
\end{proof}

\begin{lemma}
\label{lem:uniform-noise-bound}
Assume that $\boldsymbol{\xi}_c^{(t)}\sim\gN(\mathbf{0},\sigma_{\mathrm{DP}}^2\mI_{d_h})$ for all $c\in\gO_{1:t}$, and let $K_t=|\gO_{1:t}|$. Then, for every $\alpha\in(0,1)$, with probability at least $1-\alpha$,
\begin{equation}
\|\boldsymbol{\xi}_c^{(t)}\|_2
\le
r_\alpha
=
\sigma_{\mathrm{DP}}
\left(\sqrt{d_h}+\sqrt{2\log(K_t/\alpha)}\right)
\qquad
\text{for every }c\in\gO_{1:t}.
\end{equation}
\end{lemma}

\begin{proof}
For $\boldsymbol{\xi}\sim\gN(\mathbf{0},\sigma_{\mathrm{DP}}^2\mI_{d_h})$, a standard consequence of the Laurent--Massart concentration inequality for chi-square variables \citep{laurent2000adaptive} gives
\begin{equation}
\Pr\left(
\|\boldsymbol{\xi}\|_2
\ge
\sigma_{\mathrm{DP}}(\sqrt{d_h}+\sqrt{2u})
\right)
\le
e^{-u}
\end{equation}
for every $u>0$. Setting $u=\log(K_t/\alpha)$ gives
\begin{equation}
\Pr\left(\|\boldsymbol{\xi}_c^{(t)}\|_2\ge r_\alpha\right)
\le
\frac{\alpha}{K_t}
\end{equation}
for each fixed class $c$. A union bound over the $K_t$ released classes gives
\begin{equation}
\Pr\left(
\exists c\in\gO_{1:t}:
\|\boldsymbol{\xi}_c^{(t)}\|_2\ge r_\alpha
\right)
\le
\alpha,
\end{equation}
which proves the claim.
\end{proof}

\begin{proof}[Proof of \Cref{thm:high-prob-classification}]
Assume the event in \Cref{lem:uniform-noise-bound} holds. For each $c\in\gO_{1:t}$, set
\begin{equation}
\va_c^{(t)}=\mW_{\vphi}\vu_c^{(t)},
\qquad
\ve_c^{(t)}=\mW_{\vphi}\boldsymbol{\xi}_c^{(t)}.
\end{equation}
Then
\begin{equation}
\|\ve_c^{(t)}\|_2
\le
\|\mW_{\vphi}\|_{\mathrm{op}}\|\boldsymbol{\xi}_c^{(t)}\|_2
\le
\|\mW_{\vphi}\|_{\mathrm{op}}r_\alpha.
\end{equation}
From the theorem's condition,
\begin{equation}
\rho_c^{(t)}
:=
\frac{\|\ve_c^{(t)}\|_2}{\|\va_c^{(t)}\|_2}
\le
\frac{\|\mW_{\vphi}\|_{\mathrm{op}}r_\alpha}
{\|\mW_{\vphi}\vu_c^{(t)}\|_2}
<1.
\end{equation}
Apply \Cref{lem:projected-prototype} with $\va=\va_c^{(t)}$ and $\ve=\ve_c^{(t)}$. This yields
\begin{equation}
\|\tilde{\vp}_c^{(t)}-\vp_c^{(t)}\|_2
\le
2\rho_c^{(t)}
\le
\frac{2\|\mW_{\vphi}\|_{\mathrm{op}}r_\alpha}
{\|\mW_{\vphi}\vu_c^{(t)}\|_2}
\end{equation}
simultaneously for all $c\in\gO_{1:t}$. Taking the maximum over $c$ bounds $\gamma_t$. If \Cref{eq:classification-condition} holds, then
\begin{equation}
m_t(\bar{\vz})
>
2\gamma_t.
\end{equation}
The classification claim follows from \Cref{thm:dp-perturbation}. The event used above has probability at least $1-\alpha$ by \Cref{lem:uniform-noise-bound}.
\end{proof}

\section{Continual adaptation}
\label{app:continual-geometry}
Although the pretrained backbone and released pre-projection prototypes remain fixed, updating the linear projection changes both input embeddings and class prototypes, potentially affecting predictions on previously learned classes. We analyze how initialization, learning, and privacy noise affect these representations and derive sufficient conditions for preserving old-class predictions across tasks.

We write the linear projection as $g_{\vphi}(\vv) = \mW\vv$, where $\mW$ is shorthand for $\mW_{\vphi}$. As in Section~\ref{subsec:prototype-theory}, we assume that each class appears in a single task, after which its released pre-projection prototype $\vv_c = \tilde{\vp}_c^{\mathrm{pre}}$ remains fixed. Its projected representation, however, continues to change as $\mW$ is updated. Our analysis considers these released DP prototypes rather than comparing separately trained private and non-private models. Throughout, bars denote normalized embeddings, tildes identify DP prototypes and full classification margins, and all normalized vectors are assumed to be nonzero.

We study these changes through the \emph{classification margin}, defined as the difference between an example's similarity to its correct prototype and its strongest competitor. A positive margin indicates a correct prediction. We also consider \emph{pairwise margins}, which measure this difference against a specific competing class.

\subsection{Geometry at initialization}
The Johnson--Lindenstrauss lemma implies that a Gaussian random projection with sufficiently large output dimension approximately preserves cosine similarities and classification margins for a fixed collection of inputs and prototypes, provided the projection is chosen independently of them. The following theorem makes this precise for our setting. Related bounds for multiclass cosine margins under Gaussian projections were established by \citet{shi2012margin}.

\begin{theorem}[Cosine margins at initialization]
    \label{thm:initial-geometry}
    Fix a finite query set $\mathcal{X}$ and a class set $\mathcal{C}$ containing their true labels,
    with $|\mathcal{C}| \ge 2$. Assume their backbone features and released pre-projection prototypes
    are nonzero and independent of $\mW_0 \in \mathbb{R}^{d \times d_h}$, whose entries are independent
    $\mathcal{N}(0, 1/d)$. Let $\tilde{m}_{\mathrm{pre}}(\vx)$ and $\tilde{m}_0(\vx)$ be the cosine margins before and after
    projection. For $\zeta, \alpha \in (0, 1)$, if
    $d \ge C_{\mathrm{JL}}\zeta^{-2}\log((|\mathcal{X}| + |\mathcal{C}|)/\alpha)$ for a sufficiently
    large universal constant $C_{\mathrm{JL}}$, then with probability at least $1 - \alpha$,
    \begin{equation}
        |\tilde{m}_0(\vx) - \tilde{m}_{\mathrm{pre}}(\vx)| \le 2\zeta
        \qquad\text{for all }\vx \in \mathcal{X}.
        \label{eq:initial-geometry}
    \end{equation}
\end{theorem}
\begin{proof}
    We apply the Gaussian Johnson--Lindenstrauss lemma \citep{dasgupta2003elementary} to the normalized backbone features and prototypes, together with the origin. We denote this collection of unit vectors with the origin by $\mathcal{S}$ and choose the distortion $\varepsilon = \zeta/8$. Under the conditions, the lemma ensures that,
    with probability at least $1 - \alpha$, all pairwise distances satisfy
    \begin{equation}
        (1 - \varepsilon)\|\vu - \vv\|_2^2
        \le \|\mW_0 \vu - \mW_0 \vv\|_2^2
        \le (1 + \varepsilon)\|\vu - \vv\|_2^2
        \qquad (\vu, \vv \in \mathcal{S}).
        \label{eq:jl-distance-preservation}
    \end{equation}
    Because the origin belongs to $\mathcal{S}$, this also controls the length of each projected vector.
    To relate these length and distance bounds to inner products, we use the identity
    \begin{equation}
        \langle \vu, \vv\rangle
        = \frac{\|\vu\|_2^2 + \|\vv\|_2^2 - \|\vu - \vv\|_2^2}{2}.
        \label{eq:jl-inner-product-identity}
    \end{equation}
    Apply this identity before and after projection, and subtract. For unit $\vu, \vv \in \mathcal{S}$, the
    triangle inequality and the JL bounds give
    \begin{equation}
        \begin{aligned}
            \left|\langle \mW_0 \vu, \mW_0 \vv\rangle - \langle \vu, \vv\rangle \right|
                & \le \frac{1}{2}\Bigl(
            \left|\|\mW_0 \vu\|_2^2 - \|\vu\|_2^2\right|
            + \left|\|\mW_0 \vv\|_2^2 - \|\vv\|_2^2\right| \\
                & \hspace{3.5em} + \left|\|\mW_0(\vu - \vv)\|_2^2 - \|\vu - \vv\|_2^2\right|\Bigr) \\
                & \le \frac{\varepsilon}{2}\left(1 + 1 + \|\vu - \vv\|_2^2\right)
            \le 3\varepsilon.
        \end{aligned}
        \label{eq:jl-inner-product-bound}
    \end{equation}
    Here $\|\vu - \vv\|_2 \le 1 + 1 = 2$ bounds the last contribution since both $\vu$ and $\vv$ are unit vectors.
    Separately, applying the JL bound between each unit vector and the origin $\mathbf{0}$ gives
    \begin{equation}
        \begin{aligned}
            1 - \varepsilon & \le \|\mW_0 \vu - \mathbf{0} \|_2^2 \le 1 + \varepsilon, \\
            1 - \varepsilon & \le \|\mW_0 \vv - \mathbf{0} \|_2^2 \le 1 + \varepsilon.
        \end{aligned}
        \label{eq:jl-individual-lengths}
    \end{equation}
    Since $0 < \varepsilon < 1$, both lower bounds are positive. We can therefore multiply the two
    inequalities and then take square roots to obtain
    \begin{equation}
        \begin{aligned}
            (1 - \varepsilon)^2 & \le \|\mW_0 \vu\|_2^2\|\mW_0 \vv\|_2^2 \le (1 + \varepsilon)^2, \\
            1 - \varepsilon     & \le \|\mW_0 \vu\|_2\|\mW_0 \vv\|_2 \le 1 + \varepsilon.
        \end{aligned}
        \label{eq:jl-lengths-and-products}
    \end{equation}
    We now bound the change from cosine similarity before projection to cosine similarity after
    projection. Since $\vu$ and $\vv$ are unit vectors, $\cos(\vu, \vv) = \langle \vu, \vv\rangle$.
    Write $a = \langle \mW_0 \vu, \mW_0 \vv\rangle$,
    $b = \langle \vu, \vv\rangle$, and $t = \|\mW_0 \vu\|_2\|\mW_0 \vv\|_2$. The previous bounds give
    $|a - b| \le 3\varepsilon$, $|1 - t| \le \varepsilon$, and $t \ge 1 - \varepsilon > 0$. Also
    $|b| \le 1$ because $\vu$ and $\vv$ are unit vectors. We can therefore separate the inner-product error
    from the normalization error as follows:
    \begin{equation}
        \begin{aligned}
            \left|
                \underbrace{\cos(\mW_0 \vu, \mW_0 \vv)}_{\text{after projection}}
                - \underbrace{\cos(\vu, \vv)}_{\text{before projection}}
            \right|
                & = \left|\cos(\mW_0 \vu, \mW_0 \vv) - \langle \vu, \vv\rangle\right| \\
                & = \left|\frac{a}{t} - b\right| \\
                & = \left|\frac{(a - b) + b(1 - t)}{t}\right| \\
                & \le \frac{|a - b| + |b|\,|1 - t|}{t} \\
                & \le \frac{3\varepsilon + \varepsilon}{1 - \varepsilon}
            = \frac{\zeta/2}{1 - \zeta/8} \le \zeta.
        \end{aligned}
        \label{eq:jl-cosine-error}
    \end{equation}
    The last line uses $\varepsilon = \zeta/8$ and $0 < \zeta < 1$. Thus every cosine score changes by
    at most $\zeta$.

    To obtain the margin bound, fix a query $\vx$ with label $y$, and write $s_c$ and $s_c^0$ for its
    score for class $c$ before and after projection. Let $M = \max_{c \in \mathcal{C}\setminus\{y\}}s_c$
    and $M_0 = \max_{c \in \mathcal{C}\setminus\{y\}}s_c^0$ be the strongest competing scores. Since
    $s_c^0 \le s_c + \zeta \le M + \zeta$ for every competitor, $M_0 \le M + \zeta$. Reversing the roles
    of the two score sets gives $M \le M_0 + \zeta$, so $|M_0 - M| \le \zeta$, even if the strongest
    competitor changes identity. The margin is the correct-class score minus this competing score, and
    hence
    \begin{equation}
        \begin{aligned}
            |\tilde{m}_0(\vx) - \tilde{m}_{\mathrm{pre}}(\vx)|
                & = \left|(s_y^0 - M_0) - (s_y - M)\right| \\
                & = \left|(s_y^0 - s_y) - (M_0 - M)\right| \\
                & \le |s_y^0 - s_y| + |M_0 - M| \\
                & \le \zeta + \zeta = 2\zeta.
        \end{aligned}
        \label{eq:jl-final-margin}
    \end{equation}
    The JL bound holds for the entire collection $\mathcal{S}$ at once, so the margin bound holds
    simultaneously for every query.
\end{proof}

Here, $\zeta$ controls the allowed distortion and $\alpha$ the failure probability. Thus, an example with a backbone classification margin greater than $2\zeta$ retains its correct prediction after initialization with the stated probability. This establishes the initial stability of the classification margins. Next, we examine how learning updates to the projection matrix affect this stability.

\subsection{Changing projections and old-class margins}

Learning a new task updates the linear projection, changing both old input embeddings and their class prototypes. Although their backbone representations remain fixed, their relative angles and cosine similarities can change, potentially affecting earlier predictions. We now quantify how these changes affect classification margins.

We begin with the margin between the correct class and a fixed competitor. Consider an old input $\vx$ with true label $y$ and a finite set $\mathcal{C}$ of previously learned classes containing $y$, where $|\mathcal{C}| \ge 2$. Let $\vh = h_{\vtheta}(\vx)$, and for any competitor $y' \in \mathcal{C}\setminus\{y\}$, define the normalized input embedding, class prototypes, and \emph{pairwise margin} as
\begin{equation}
    \bar{\vz}(\mW) = \frac{\mW \vh}{\|\mW \vh\|_2}, \qquad
    \tilde{\vp}_c(\mW) = \frac{\mW \vv_c}{\|\mW \vv_c\|_2}, \qquad
    M_{y, y'}(\mW) = \bar{\vz}(\mW)^\top[\tilde{\vp}_y(\mW) - \tilde{\vp}_{y'}(\mW)].
    \label{eq:adaptive-pairwise-margin}
\end{equation}
A positive pairwise margin means that the correct class is more similar to the input than the specified competitor. The full classification margin, denoted by $\tilde{m}$ as in \Cref{subsec:prototype-theory}, instead compares the correct class with its strongest competitor:
\begin{equation}
    \begin{aligned}
        \tilde{m}_{\mathcal{C}}(\mW)
            & := \bar{\vz}(\mW)^\top\tilde{\vp}_y(\mW)
                - \max_{c \in \mathcal{C}\setminus\{y\}}
                    \bar{\vz}(\mW)^\top\tilde{\vp}_c(\mW) \\
            & = \min_{y' \in \mathcal{C}\setminus\{y\}}M_{y, y'}(\mW).
    \end{aligned}
    \label{eq:adaptive-full-margin}
\end{equation}
We first analyze pairwise margins because they are differentiable whenever the projected vectors are nonzero, whereas the strongest competitor may change during learning. We then extend the results to the full classification margin in \Cref{cor:adaptive-full-margin}.

To quantify how a small update $\Delta\mW$ changes the pairwise margin, we consider the cosine similarity to each prototype separately. For $c \in \{y,y'\}$, define
\begin{equation}
    \mG_c := \nabla_{\mW}\bigl[\bar{\vz}(\mW)^\top \tilde{\vp}_c(\mW)\bigr]
    = \nabla_{\mW}\left[\frac{(\mW \vh)^\top(\mW \vv_c)}{\|\mW \vh\|_2\|\mW \vv_c\|_2}\right].
    \label{eq:adaptive-score-gradient-definition}
\end{equation}
Since both the input embedding and prototype depend on $\mW$, updating the projection changes both terms in the similarity. For a small update, the similarity changes approximately by $\langle \mG_c, \Delta\mW\rangle_F$. Consequently, the pairwise margin changes approximately by $\langle \mG_y - \mG_{y'}, \Delta\mW\rangle_F$. \Cref{thm:adaptive-margin} gives the explicit gradients and bounds the approximation error.

\begin{theorem}[One-step margin change]
    \label{thm:adaptive-margin}
    Let $\Delta \mW$ be any sufficiently small projection update. Then
    \begin{equation}
        \begin{aligned}
            M_{y, y'}(\mW + \Delta \mW)
                        & = M_{y, y'}(\mW) + \langle \mG_y - \mG_{y'}, \Delta \mW\rangle_F + R_{y, y'}, \\
            |R_{y, y'}| & \le K_{y, y'}\|\Delta \mW\|_F^2,
        \end{aligned}
        \label{eq:adaptive-margin-change}
    \end{equation}
    where $\|\Delta \mW\|_F^2$ is the squared Frobenius norm of $\Delta \mW$, and $K_{y, y'}$ is finite in a
    neighborhood with projected norms bounded away from zero. For $c \in \{y, y'\}$, writing $\bar{\vz} = \bar{\vz}(\mW)$
    and $\tilde{\vp}_c = \tilde{\vp}_c(\mW)$, the score gradient is
    \begin{equation}
        \mG_c = \frac{(\mI - \bar{\vz}\bar{\vz}^\top)\tilde{\vp}_c \vh^\top}{\|\mW \vh\|_2}
        + \frac{(\mI - \tilde{\vp}_c\tilde{\vp}_c^\top)\bar{\vz} \vv_c^\top}{\|\mW \vv_c\|_2}.
        \label{eq:adaptive-margin-gradient}
    \end{equation}
\end{theorem}

The two terms in $\mG_c$ capture how the similarity to class $c$ changes due to movement of the input embedding and its prototype, respectively. Their difference, $\mG_y - \mG_{y'}$, determines how the margin between the correct and competing classes changes to first order. A positive inner product $\langle \mG_y - \mG_{y'}, \Delta\mW\rangle_F$ indicates an increasing margin, strengthening the preference for the correct class, while a negative value indicates a decreasing margin that could eventually reverse the prediction. The remainder $R_{y,y'}$ captures the approximation error, which is bounded by a term proportional to $\|\Delta\mW\|_F^2$ and therefore decreases quadratically as the update approaches zero.

\begin{proof}
    For $n(\va) = \va/\|\va\|_2$, differentiation in direction $\vb$ gives
    \begin{equation}
        \left.\frac{d}{dt}n(\va + t \vb)\right|_{t = 0}
        = \frac{\vb}{\|\va\|_2} - \frac{\va(\va^\top \vb)}{\|\va\|_2^3}
        = \frac{\mI - n(\va)n(\va)^\top}{\|\va\|_2}\,\vb.
        \label{eq:margin-proof-normalization}
    \end{equation}
    Let $\mE$ be any change in the projection matrix. Applying this identity to the input and the
    prototype, respectively, yields
    \begin{align}
        \left.\frac{d}{dt}\bar{\vz}(\mW + t \mE)\right|_{t = 0}
            & = \frac{(\mI - \bar{\vz}\bar{\vz}^\top)\mE \vh}{\|\mW \vh\|_2}, \label{eq:margin-proof-input} \\
        \left.\frac{d}{dt}\tilde{\vp}_c(\mW + t \mE)\right|_{t = 0}
            & = \frac{(\mI - \tilde{\vp}_c\tilde{\vp}_c^\top)\mE \vv_c}{\|\mW \vv_c\|_2}.\label{eq:margin-proof-prototype}
    \end{align}
    Here $\bar{\vz} = \bar{\vz}(\mW)$ and $\tilde{\vp}_c = \tilde{\vp}_c(\mW)$.

    The product rule combines the input and prototype contributions:
    \begin{equation}
        \begin{aligned}
            \left.\frac{d}{dt}\bigl[\bar{\vz}(\mW + t \mE)^\top \tilde{\vp}_c(\mW + t \mE)\bigr]\right|_{t = 0}
                & = \frac{\tilde{\vp}_c^\top(\mI - \bar{\vz}\bar{\vz}^\top)\mE \vh}{\|\mW \vh\|_2} \\
                & \quad + \frac{\bar{\vz}^\top(\mI - \tilde{\vp}_c\tilde{\vp}_c^\top)\mE \vv_c}{\|\mW \vv_c\|_2} \\
                & = \langle \mG_c, \mE\rangle_F.
        \end{aligned}
        \label{eq:margin-proof-score}
    \end{equation}
    The last equality uses $\va^\top \mE\vb = \langle \va\vb^\top, \mE\rangle_F$ and the expression for $\mG_c$ in
    \cref{eq:adaptive-margin-gradient}. Since the margin subtracts the score for $y'$ from the score for
    $y$,
    \begin{equation}
        \nabla_{\mW}M_{y, y'}(\mW) = \mG_y - \mG_{y'}.
        \label{eq:margin-proof-gradient}
    \end{equation}

    Using the gradient above, Taylor's theorem gives
    \begin{equation}
        M_{y, y'}(\mW + \Delta \mW)
        = M_{y, y'}(\mW) + \langle \mG_y - \mG_{y'}, \Delta \mW\rangle_F + R_{y, y'}.
        \label{eq:margin-proof-taylor}
    \end{equation}
    Normalization is smooth when the projected vectors are nonzero. In a sufficiently small neighborhood
    where their norms stay away from zero, the second derivative is bounded. Thus
    \begin{equation}
        \begin{aligned}
            K_{y, y'}
                        & = \frac{1}{2}\sup_{0 \le s \le 1}
            \left\|\nabla_{\mW}^2M_{y, y'}(\mW + s\Delta \mW)\right\|_{\mathrm{op}} < \infty, \\
            |R_{y, y'}| & \le K_{y, y'}\|\Delta \mW\|_F^2.
        \end{aligned}
        \label{eq:margin-proof-remainder}
    \end{equation}
    Here the second derivative measures curvature, and its operator norm uses the Frobenius norm on
    projection matrices. A uniform bound on this curvature in the neighborhood provides a constant valid
    for all sufficiently small updates.
\end{proof}

\paragraph{How privacy noise changes an old margin.}
In DP-SGD, the projection matrix is updated using clipped learning gradients and added Gaussian noise. Both can affect old-class margins, with privacy noise potentially increasing or decreasing them. Building on the local approximation in \Cref{thm:adaptive-margin}, the following theorem separates these contributions and provides a probabilistic bound on the magnitude of the noise-induced margin change.

\begin{theorem}[Effect of DP-SGD noise on an old margin]
    \label{thm:adaptive-dpsgd-margin}
    Fix the current model, old input, released prototypes, sampled minibatch, and previous randomness,
    and denote this information by $\mathcal{I}$. Consider a DP-SGD step without momentum or adaptive
    rescaling:
    \begin{equation}
        \Delta \mW = -\eta(\mG_{\mathrm{clip}} + \nu \mZ), \qquad
        \nu = \frac{\sigma_{\mathrm{DP\text{-}SGD}}C}{B}, \qquad
        Z_{ij}\stackrel{\mathrm{iid}} \sim \mathcal{N}(0, 1),
        \label{eq:adaptive-dpsgd}
    \end{equation}
    where $\eta > 0$ is the learning rate, $C$ the clipping threshold, and $\mG_{\mathrm{clip}}$ the sum
    of clipped per-example gradients divided by the expected batch size $B$. The noise matrix $\mZ$
    is independent of $\mathcal{I}$, so only $\mZ$ remains random conditional on $\mathcal{I}$. Define the
    first-order noise contribution by $\omega_{y, y'} = -\eta \nu \langle \mG_y - \mG_{y'}, \mZ\rangle_F$. Then
    \begin{equation}
        \omega_{y, y'} \mid \mathcal{I}
        \sim \mathcal{N}\!\left(0, \eta^2\nu^2\|\mG_y - \mG_{y'}\|_F^2\right).
        \label{eq:dpsgd-theorem-noise}
    \end{equation}
    For every $\alpha \in (0, 1)$,
    \begin{equation}
        \Pr\!\left(
            |\omega_{y, y'}| \le \eta \nu\|\mG_y - \mG_{y'}\|_F\sqrt{2\log(2/\alpha)}
            \,\middle|\,\mathcal{I}\right) \ge 1 - \alpha.
        \label{eq:dpsgd-theorem-probability}
    \end{equation}
    Whenever the realized update stays in the neighborhood of \Cref{thm:adaptive-margin}, the exact
    pairwise margin change is
    \begin{equation}
        \begin{aligned}
            M_{y, y'}(\mW + \Delta \mW) - M_{y, y'}(\mW)
                        & = -\eta \langle \mG_y - \mG_{y'}, \mG_{\mathrm{clip}}\rangle_F + \omega_{y, y'} + R_{y, y'}, \\
            |R_{y, y'}| & \le K_{y, y'}\|\Delta \mW\|_F^2.
        \end{aligned}
        \label{eq:dpsgd-theorem-margin}
    \end{equation}
\end{theorem}

\begin{proof}
    Substituting the update into \cref{eq:adaptive-margin-change} and distributing the inner product
    yields
    \begin{equation}
        \begin{aligned}
            M_{y, y'}(\mW + \Delta \mW) - M_{y, y'}(\mW)
                & = \langle \mG_y - \mG_{y'}, \Delta \mW\rangle_F + R_{y, y'} \\
                & = \left \langle \mG_y - \mG_{y'}, - \eta(\mG_{\mathrm{clip}} + \nu \mZ)\right \rangle_F + R_{y, y'} \\
                & = -\eta \langle \mG_y - \mG_{y'}, \mG_{\mathrm{clip}}\rangle_F \\
                & \quad - \eta \nu \langle \mG_y - \mG_{y'}, \mZ\rangle_F + R_{y, y'}.
        \end{aligned}
        \label{eq:adaptive-noisy-margin}
    \end{equation}
    In the last two lines, the first term is the effect of the clipped learning gradient on the old
    margin, and the second is the contribution of privacy noise. Write this noise contribution as
    \begin{equation}
        \omega_{y, y'} := -\eta \nu \langle \mG_y - \mG_{y'}, \mZ\rangle_F
        = -\eta \nu \sum_{i = 1}^{d}\sum_{j = 1}^{d_h}(\mG_y - \mG_{y'})_{ij}Z_{ij}.
        \label{eq:adaptive-noise-sum}
    \end{equation}
    Conditional on $\mathcal{I}$, the coefficients are fixed and the $Z_{ij}$ are independent standard
    Gaussians. Their means are zero, their variances are one, and independence removes the cross terms
    in the variance. Consequently,
    \begin{equation}
        \begin{aligned}
            \mathbb{E}[\omega_{y, y'} \mid \mathcal{I}]
                & = -\eta \nu \sum_{i = 1}^{d}\sum_{j = 1}^{d_h}(\mG_y - \mG_{y'})_{ij}\,\mathbb{E}[Z_{ij} \mid \mathcal{I}] = 0, \\
            \operatorname{Var}(\omega_{y, y'} \mid \mathcal{I})
                & = \eta^2\nu^2\sum_{i = 1}^{d}\sum_{j = 1}^{d_h}(\mG_y - \mG_{y'})_{ij}^{\,2} \\
                & = \eta^2\nu^2\|\mG_y - \mG_{y'}\|_F^2.
        \end{aligned}
        \label{eq:adaptive-noise-moments}
    \end{equation}
    Since a weighted sum of independent Gaussian variables is Gaussian, these mean and variance
    calculations give
    \begin{equation}
        \omega_{y, y'} \mid \mathcal{I}
        \sim \mathcal{N}\!\left(0, \eta^2\nu^2\|\mG_y - \mG_{y'}\|_F^2\right).
        \label{eq:adaptive-noise-variance}
    \end{equation}
    To obtain the probability bound, let $s=\eta\nu\|\mG_y-\mG_{y'}\|_F$. If $s=0$, then $\omega_{y,y'}=0$ almost surely. Otherwise, $\omega_{y,y'}/s$ is standard normal conditional on $\mathcal{I}$. Applying the standard two-sided Gaussian tail bound gives
    \begin{equation}
        \Pr\left(
        |\omega_{y,y'}| >
        s\sqrt{2\log(2/\alpha)}
        \,\middle|\,\mathcal{I}
        \right) \le \alpha.
    \end{equation}
    The remainder bound follows from \Cref{thm:adaptive-margin}, completing the proof.
\end{proof}

\begin{corollary}[Full classification margin]
    \label{cor:adaptive-full-margin}
    Suppose the most similar competing class at the current projection is unique, and write
    \begin{equation}
        y^\star := \arg\max_{c \in \mathcal{C}\setminus\{y\}}
            \bar{\vz}(\mW)^\top\tilde{\vp}_c(\mW).
        \label{eq:adaptive-strongest-competitor}
    \end{equation}
    For sufficiently small updates $\Delta\mW$, this class remains the strongest competitor, so
    \begin{equation}
        \begin{aligned}
            \tilde{m}_{\mathcal{C}}(\mW + \Delta\mW) - \tilde{m}_{\mathcal{C}}(\mW)
                & = M_{y, y^\star}(\mW + \Delta\mW)
                    - M_{y, y^\star}(\mW).
        \end{aligned}
        \label{eq:adaptive-full-margin-change}
    \end{equation}
    Thus \Cref{thm:adaptive-margin,thm:adaptive-dpsgd-margin} apply to the full margin with
    $y' = y^\star$, provided the realized update is sufficiently small.
\end{corollary}
\begin{proof}
    Because there are finitely many competitors, uniqueness gives a positive gap between the
    largest competing score and every other competing score. These scores are continuous near
    $\mW$, so the gap remains positive for sufficiently small updates. The full margin is therefore
    the gap to the same class $y^\star$ before and after the update, giving
    \cref{eq:adaptive-full-margin-change}. For DP-SGD, $y^\star$ is determined by the current
    information $\mathcal{I}$, before drawing the fresh noise, so the Gaussian noise calculation in
    \Cref{thm:adaptive-dpsgd-margin} also applies with this choice.
\end{proof}

\Cref{thm:adaptive-dpsgd-margin} approximates the change in an old-class margin by separating the contributions of the clipped learning gradient and privacy noise, with a probabilistic bound on the noise contribution $\omega_{y,y'}$. Since the margin depends nonlinearly on the projection, the approximation also includes an error term, which \Cref{thm:adaptive-margin} bounds by a constant times the squared update size for sufficiently small updates.

Both the learning gradient and privacy noise can increase or decrease the margin, potentially reversing an earlier prediction when the initial margin is small. Since updating the projection moves the input embedding and both prototypes simultaneously, $\mG_y-\mG_{y'}$ captures their combined effects, which may reinforce or cancel each other.

Although our experiments use DP-Adam, the Gaussian probability bound in \Cref{thm:adaptive-dpsgd-margin} applies specifically to DP-SGD. Unlike DP-SGD, DP-Adam rescales gradients using running statistics that depend on previous noisy gradients, so its updates do not generally have a simple additive Gaussian form. Nevertheless, the local approximation in \Cref{thm:adaptive-margin} still applies to sufficiently small DP-Adam updates.

\paragraph{Why new examples affect old representations.}
Learning from new examples can change old representations because they share the same trainable projection. During training, the backbone features and prototype targets remain fixed, while the projection matrix is updated. The projected prototypes are then recomputed after training (Algorithm~\ref{alg:ours-training}).

To understand how these updates affect old representations, consider a new training example $i$ with backbone feature $\vh_i = h_{\vtheta}(\vx_i)$ and projected embedding $\vz_i = \mW\vh_i$. Let $\mathcal{L}_{\mathrm{pcl},i}$ and $\mathcal{L}_{\mathrm{push},i}$ denote its per-example losses from \cref{eq:pcl,eq:push}, including embedding normalization but excluding the batch factor $1/B$. Their weighted sum and gradient with respect to $\vz_i$ are
\begin{equation}
    \begin{aligned}
        \ell_i(\mW) & = \lambda_{\mathrm{pcl}}\mathcal{L}_{\mathrm{pcl},i}(\vz_i)
            + \lambda_{\mathrm{push}}\mathcal{L}_{\mathrm{push},i}(\vz_i), \\
        \va_i & := \lambda_{\mathrm{pcl}}\nabla_{\vz_i}\mathcal{L}_{\mathrm{pcl},i}(\vz_i)
            + \lambda_{\mathrm{push}}\nabla_{\vz_i}\mathcal{L}_{\mathrm{push},i}(\vz_i).
    \end{aligned}
    \label{eq:alignment-example-loss}
\end{equation}
At ties in the push-away loss, we use a valid subgradient.

Now consider an old backbone feature or released pre-projection prototype $\vv$, whose projected representation is $\mW\vv$. Applying the chain rule gives
\begin{equation}
    \begin{aligned}
        \nabla_{\mW}\ell_i(\mW) & = \va_i \vh_i^\top, \\
        [\nabla_{\mW}\ell_i(\mW)]\vv & = \va_i(\vh_i^\top \vv) = \va_i\langle \vh_i, \vv\rangle.
    \end{aligned}
    \label{eq:alignment-chain-rule}
\end{equation}
This shows that the effect of the learning gradient on an old representation depends on its alignment with the new example's backbone feature.
In particular, if $\vv$ is orthogonal to every new feature $\vh_i$ in the minibatch, the PCL and push-away gradients have no effect on $\mW\vv$. Gradient clipping preserves this property, although adaptive rescaling in DP-Adam does not necessarily preserve it.
A similar relationship between feature directions and gradient updates is used in Gradient Projection Memory~\citep{saha2021gradient}.

However, privacy noise can still change the old representation, even when these learning gradients have no effect. Since Gaussian noise is added across all projection directions, for any fixed nonzero $\vv$, the noise in \cref{eq:adaptive-dpsgd} satisfies
$\mZ\vv \sim \mathcal{N}(\mathbf{0}, \|\vv\|_2^2\mI_d)$.
The preservation loss also contributes separately to the projection update and may change the old representation.

\paragraph{From one update to a sequence of tasks.}
We now extend the analysis from individual updates to a sequence of tasks. The main idea is that an old prediction remains correct among previously learned classes if the accumulated movement of its embedding and their prototypes is sufficiently small relative to its earlier classification margin. The following theorem formalizes this sufficient condition for any sequence of projection updates, without assuming that individual updates are small.

To track an old prediction across tasks, consider an input $(\vx,y)$ and fix the set of previously learned classes $\mathcal{C}=\gO_{1:s}$, where $y\in\mathcal{C}$ and $|\mathcal{C}|\ge 2$. We compare the input against this same class set throughout, excluding classes introduced in later tasks. Let $\bar{\vz}_k=\bar{\vz}(\mW_{\vphi^{(k)}})$ and $\tilde{\vp}_{c,k}=\tilde{\vp}_c(\mW_{\vphi^{(k)}})$ denote the normalized input embedding and class prototypes after task $k$, respectively. We define the similarity score for class $c$ and the classification margin as
\begin{equation}
    \begin{aligned}
        s_{c,k} &:= \bar{\vz}_k^\top\tilde{\vp}_{c,k}, \\
        \tilde{m}_{k,\mathcal{C}}(\vx) &:= s_{y,k} - \max_{c\in\mathcal{C}\setminus\{y\}}s_{c,k}.
    \end{aligned}
    \label{eq:task-score-and-margin}
\end{equation}

\begin{theorem}[Old-class margins across tasks]
    \label{thm:adaptive-task-margin}
    Let $s < t$ and assume the normalized embeddings and prototypes above are well-defined at tasks
    $s, \ldots, t$. Then
    \begin{equation}
        \tilde{m}_{t, \mathcal{C}}(\vx) \ge \tilde{m}_{s, \mathcal{C}}(\vx)
        - 2\sum_{k = s + 1}^{t}\left(\|\bar{\vz}_k - \bar{\vz}_{k - 1}\|_2
            + \max_{c \in \mathcal{C}}\|\tilde{\vp}_{c, k} - \tilde{\vp}_{c, k - 1}\|_2\right).
        \label{eq:task-margin-theorem}
    \end{equation}
    If the right-hand side is positive, $\vx$ remains correctly classified among the classes in
    $\mathcal{C}$ after task $t$.
\end{theorem}

\begin{proof}
    First consider the change in one score between tasks $k - 1$ and $k$. Adding and subtracting
    $\bar{\vz}_{k - 1}^\top \tilde{\vp}_{c, k}$ gives
    \begin{equation}
        \begin{aligned}
            |s_{c, k} - s_{c, k - 1}|
                & = \left|(\bar{\vz}_k - \bar{\vz}_{k - 1})^\top \tilde{\vp}_{c, k}
            + \bar{\vz}_{k - 1}^\top(\tilde{\vp}_{c, k} - \tilde{\vp}_{c, k - 1})\right| \\
                & \le \|\bar{\vz}_k - \bar{\vz}_{k - 1}\|_2\|\tilde{\vp}_{c, k}\|_2
            + \|\bar{\vz}_{k - 1}\|_2\|\tilde{\vp}_{c, k} - \tilde{\vp}_{c, k - 1}\|_2 \\
                & = \|\bar{\vz}_k - \bar{\vz}_{k - 1}\|_2 + \|\tilde{\vp}_{c, k} - \tilde{\vp}_{c, k - 1}\|_2.
        \end{aligned}
        \label{eq:task-score-change}
    \end{equation}
    The inequality uses Cauchy--Schwarz, and the last line uses the unit norms of the embeddings and
    prototypes.

    Next, the largest competing score changes by at most the largest individual score change, since
    $|\max_c a_c - \max_c b_c| \le \max_c|a_c - b_c|$. Applying this to the margin gives
    \begin{equation}
        \begin{aligned}
            |\tilde{m}_{k, \mathcal{C}}(\vx) - \tilde{m}_{k - 1, \mathcal{C}}(\vx)|
                & \le |s_{y, k} - s_{y, k - 1}|
            + \max_{c \in \mathcal{C}\setminus\{y\}}|s_{c, k} - s_{c, k - 1}| \\
                & \le 2\left(\|\bar{\vz}_k - \bar{\vz}_{k - 1}\|_2
                + \max_{c \in \mathcal{C}}\|\tilde{\vp}_{c, k} - \tilde{\vp}_{c, k - 1}\|_2\right).
        \end{aligned}
        \label{eq:task-single-margin-change}
    \end{equation}
    The factor two accounts for the possible decrease in the correct-class score and increase in the
    competing score. Finally, write the total margin change as the sum of successive changes and apply
    this bound to each term:
    \begin{equation}
        \begin{aligned}
            \tilde{m}_{t, \mathcal{C}}(\vx)
                & = \tilde{m}_{s, \mathcal{C}}(\vx)
            + \sum_{k = s + 1}^{t}\bigl(\tilde{m}_{k, \mathcal{C}}(\vx) - \tilde{m}_{k - 1, \mathcal{C}}(\vx)\bigr) \\
                & \ge \tilde{m}_{s, \mathcal{C}}(\vx)
            - 2\sum_{k = s + 1}^{t}\left(\|\bar{\vz}_k - \bar{\vz}_{k - 1}\|_2
                + \max_{c \in \mathcal{C}}\|\tilde{\vp}_{c, k} - \tilde{\vp}_{c, k - 1}\|_2\right).
        \end{aligned}
        \label{eq:adaptive-task-margin}
    \end{equation}
    If the resulting margin is positive, the correct-class score exceeds every competing score within
    $\mathcal{C}$.
\end{proof}

\Cref{thm:adaptive-task-margin} shows that controlling accumulated representation drift can preserve predictions among previously learned classes. Our preservation loss encourages this by limiting changes to synthetic supports representing old classes. However, it does not guarantee that training satisfies the required movement bound. Moreover, the theorem does not account for newly introduced classes. We discuss these limitations in Appendix~\ref{app:theory-scope}.

\subsection{Scope and limits of an end-to-end guarantee}
\label{app:theory-scope}
Our geometric analysis provides sufficient conditions for preserving old-class predictions, but does not guarantee that training satisfies them. An end-to-end guarantee would require showing that the training procedure controls representation drift as in \Cref{thm:adaptive-task-margin}, while also maintaining separation from newly introduced classes. Establishing this faces two main challenges.

First, our training objective is nonconvex in general, and some of its components may be nondifferentiable. For example, cosine normalization makes the PCL loss nonconvex in $\mW$. Consider a fixed positive prototype $\ve_1 = (1,0)^\top$ and a negative prototype $-\ve_1$. The per-example PCL loss reduces to
\begin{equation}
    f(\vz) := -\frac{z_1}{\|\vz\|_2}, \qquad
    \ell_{\mathrm{pcl}}(\mW) = \frac{2}{\tau}f(\mW\vh).
    \label{eq:scope-pcl-example}
\end{equation}
For a convex function, the value at the midpoint cannot exceed the average of the endpoint values. However, choosing $\vu=(-1,0)^\top$ and $\vv=(0,1)^\top$ gives
\begin{equation}
    f\!\left(\frac{\vu+\vv}{2}\right)
    = \frac{1}{\sqrt{2}}
    > \frac{1}{2}
    = \frac{f(\vu)+f(\vv)}{2},
    \label{eq:scope-convexity-violation}
\end{equation}
violating convexity. Since $\mW\vh$ is linear in $\mW$, the same counterexample applies to the projection matrix.

The push-away loss can also be nondifferentiable when competing prototypes have equal similarity scores but different gradients, analogous to the cusp in $\max\{t,-t\}=|t|$. Although PCL is smooth for nonzero projected inputs and the RBF preservation loss is smooth in $\mW$, normalization introduces inverse projected norms that complicate uniform gradient bounds. Gradient clipping and DP-Adam's history-dependent updates introduce further challenges for analyzing the training dynamics.

Second, convergence of the training objective would not necessarily guarantee retention of old predictions. Training uses new examples and synthetic supports for old classes, whereas forgetting is measured on the original old inputs. An end-to-end guarantee would therefore require additional assumptions connecting the synthetic supports to old representations, controlling their accumulated movement, and maintaining separation from newly introduced classes.

These challenges explain why our results establish geometric sufficient conditions rather than guarantees for the full training procedure. They do not, however, rule out stronger guarantees under additional assumptions.

\section{Details of our method}\label{app:algorithms}

Algorithms~\ref{alg:ours-training} and~\ref{alg:inference} provide pseudocode for the training and inference procedures of our method introduced in Section~\ref{sec:method}, respectively.

% train
\begin{algorithm}[h]
\caption{Training algorithm of our method}
\label{alg:ours-training}
\begin{algorithmic}[1]

\Require Number of tasks $T$, target privacy budget $(\epsilon,\delta)$,
DP-SGD hyperparameters $\Lambda_{\mathrm{DP}}$

\State Initialize projection $g_{\vphi^{(0)}}$ with Gaussian random weights
\State Initialize an empty pre-projection prototype store

\For{$t \in [T]$}

    \State Get task dataset $\gD_t$

    \State Calibrate DP-SGD noise $\sigma_{\mathrm{DP\text{-}SGD}}$ using the privacy budget and PLD composition

    \Statex \Comment{\textbf{Private mechanism 1: label release}}
    \State Privately release task labels $\gO_t$

    \For{$c \in \gO_t \setminus \gO_{1:t-1}$}
    \State
    $\tilde{\vp}_c^{\mathrm{pre}(t-1)}
    \gets \mathbf{0}$
    \EndFor
    
    \Statex \Comment{\textbf{Private mechanism 2: prototype computation}}
    \For{$c \in \gO_t$}
        \State
        $\tilde{\vp}_c^{\mathrm{pre}(t)}
        \gets
        \tilde{\vp}_c^{\mathrm{pre}(t-1)}
        +
        \displaystyle\sum_{(\vx,y)\in\gD_{t,c}}
        \frac{\encoder_{\vtheta}(\vx)}
        {\|\encoder_{\vtheta}(\vx)\|_2}
        +
        \boldsymbol{\xi}_c^{(t)}$
    \EndFor

    \Statex \Comment{\textbf{Construct projected prototypes}}
    \For{$c \in \gO_{1:t}$}
        \State
        $\tilde{\vp}_c^{(t)}
        \gets
        \dfrac{
        g_{\vphi^{(t-1)}}(
        \tilde{\vp}_c^{\mathrm{pre}(t)})
        }{
        \left\|
        g_{\vphi^{(t-1)}}(
        \tilde{\vp}_c^{\mathrm{pre}(t)})
        \right\|_2
        }$
    \EndFor

    \Statex \Comment{\textbf{Private mechanism 3: DP-SGD training}}
    \State
    $\mathcal{L}
    =
    \lambda_{\mathrm{pcl}}\mathcal{L}_{\mathrm{pcl}}
    +
    \lambda_{\mathrm{push}}\mathcal{L}_{\mathrm{push}}
    +
    \lambda_{\mathrm{preserve}}\mathcal{L}_{\mathrm{preserve}}$

    \State
    $\vphi^{(t)}
    \gets
    \operatorname{DP\text{-}SGD}
    \left(
    \vphi^{(t-1)},
    \gD_t,
    \mathcal{L},
    \Lambda_{\mathrm{DP}},
    \sigma_{\mathrm{DP\text{-}SGD}}
    \right)$

    \Statex \Comment{\textbf{Update projected prototypes}}
    \For{$c \in \gO_{1:t}$}
        \State
        $\tilde{\vp}_c^{(t)}
        \gets
        \dfrac{
        g_{\vphi^{(t)}}(
        \tilde{\vp}_c^{\mathrm{pre}(t)})
        }{
        \left\|
        g_{\vphi^{(t)}}(
        \tilde{\vp}_c^{\mathrm{pre}(t)})
        \right\|_2
        }$
    \EndFor

    \State Save $\vphi^{(t)}$, $\{\tilde{\vp}_c^{\mathrm{pre}(t)}\}_{c\in\gO_{1:t}}$, $\{\tilde{\vp}_c^{(t)}\}_{c\in\gO_{1:t}}$
\EndFor

\State \Return
$\vphi^{(T)}$, $\{\tilde{\vp}_c^{\mathrm{pre}(T)}\}_{c\in\gO_{1:T}}$, 
$\{\tilde{\vp}_c^{(T)}\}_{c\in\gO_{1:T}}$

\end{algorithmic}
\end{algorithm}

% inference 
\begin{algorithm}[h]
\caption{Inference with DP prototypes at task $t \in \{1,\dots,T\}$}
\label{alg:inference}
\begin{algorithmic}[1]

\Require Test input $\vx$, frozen backbone $\encoder_{\vtheta}$, projection parameters $\vphi^{(t)}$, prototypes $\{\tilde{\vp}_c^{(t)}\}_{c\in\mathcal C}$

\State $\vz \gets g_{\vphi^{(t)}}(\encoder_{\vtheta}(\vx))$

\State
  $\displaystyle
  \hat y \gets
  \arg\max_{c\in\mathcal C}
  \operatorname{cos}\!\left(\vz,\tilde{\vp}_c^{(t)}\right)$

\State \Return $\hat{y}$

\end{algorithmic}
\end{algorithm}

\section{PLD accounting}\label{app:pld_composition}

To account for the privacy loss of the multiple private mechanisms used within each task, we apply composition based on privacy loss distributions (PLDs), rather than basic composition, which directly sums the privacy parameters of the individual mechanisms.
\subsection{Privacy loss distribution}

A privacy loss distribution (PLD) describes the distribution of the
privacy loss induced by a randomized mechanism. We first define the
privacy loss function and then the corresponding PLD.

\begin{definition}[Privacy loss function]
Let \(P_X\) and \(P_Y\) denote the distributions of
\(\mathcal{M}(X)\) and \(\mathcal{M}(Y)\), respectively, for neighbouring
datasets \(X \sim Y\), and assume \(P_X \ll P_Y\).
The privacy loss function of \(P_X\) relative to \(P_Y\) is
\begin{equation}
    \mathcal{L}_{X/Y}(z)
    =
    \log \frac{dP_X}{dP_Y}(z).
\end{equation}
When \(P_X\) and \(P_Y\) admit densities \(f_X\) and \(f_Y\), this reduces to
\begin{equation}
    \mathcal{L}_{X/Y}(z)
    =
    \log \frac{f_X(z)}{f_Y(z)}.
\end{equation}
\end{definition}

\begin{definition}[Privacy loss distribution]
The privacy loss distribution (PLD) of \(\mathcal{M}(X)\) relative to
\(\mathcal{M}(Y)\) is the pushforward of \(P_X\) under
\(\mathcal{L}_{X/Y}\):
\begin{equation}
    \omega_{X/Y}
    =
    (\mathcal{L}_{X/Y})_{\#} P_X.
\end{equation}
Equivalently, for every measurable set \(A \subseteq \mathbb{R}\),
\begin{equation}
    \omega_{X/Y}(A)
    =
    P_X\!\left(\mathcal{L}_{X/Y}^{-1}(A)\right)
    =
    \Pr_{Z \sim P_X}
    \left[\mathcal{L}_{X/Y}(Z) \in A\right].
\end{equation}
\end{definition}

Representing each mechanism through its PLD enables composition at the
level of the full privacy-loss distribution, rather than only through
individual \((\epsilon,\delta)\) guarantees. We use this framework for the
privacy accounting of our method.

\subsection{Implementation details}

Our method contains three DP mechanisms within each task: DP label release, DP prototype computation, and DP training of the projection layer. For each task, we construct the PLD of each DP mechanism and numerically compose them using Google’s dp-accounting library~\citep{google2020dpaccounting}. Given a target privacy budget $(\epsilon,\delta)$, we allocate a fraction of the budget to label release and use a fraction $\alpha$ of the remaining budget to calibrate the prototype mechanism. We then calibrate the DP-SGD noise multiplier such that the composition of all mechanisms satisfies the target privacy guarantee. The complete procedure is summarised in Algorithm~\ref{alg:pld-calibration}.

To be specific, the label-release mechanism is represented by a discrete PLD constructed from neighbouring output distributions of the truncated geometric
mechanism. The prototype computation is modeled as a Gaussian mechanism with sensitivity $1$. DP-SGD is represented as a subsampled Gaussian mechanism whose single-step PLD is self-composed over all training steps. We then compose the PLDs of label release, prototype computation, and
DP-SGD.

Importantly, $\alpha$ is used only to calibrate the prototype mechanism to $(\alpha\epsilon_{\mathrm{rem}},\alpha\delta_{\mathrm{rem}})$. We do not independently assign the complementary budget $((1-\alpha)\epsilon_{\mathrm{rem}},(1-\alpha)\delta_{\mathrm{rem}})$ to DP-SGD. Instead, we calibrate the DP-SGD noise multiplier by binary search directly against the composed PLD so that the overall mechanism satisfies the target $(\epsilon,\delta)$ guarantee. 

\begin{algorithm}[t]
\caption{PLD-based privacy calibration}
\label{alg:pld-calibration}
\begin{algorithmic}[1]

\Require Target privacy guarantee $(\epsilon,\delta)$,
label-release fraction $f_{\mathrm{label}}$,
prototype fraction $\alpha$,
sampling probability $q$,
number of training steps $S$,
clipping norm $C$

\Ensure Prototype noise scale $\sigma_{\mathrm{proto}}$ and
DP-SGD noise multiplier $\sigma_{\mathrm{DP\text{-}SGD}}$

\Statex \Comment{\textbf{Allocate privacy budget}}
\State
$(\epsilon_{\mathrm{label}},\delta_{\mathrm{label}})
\gets
f_{\mathrm{label}}(\epsilon,\delta)$

\State
$(\epsilon_{\mathrm{rem}},\delta_{\mathrm{rem}})
\gets
(\epsilon,\delta)
-
(\epsilon_{\mathrm{label}},\delta_{\mathrm{label}})$

\State
$(\epsilon_{\mathrm{proto}},\delta_{\mathrm{proto}})
\gets
\alpha(\epsilon_{\mathrm{rem}},\delta_{\mathrm{rem}})$

\Statex \Comment{\textbf{Construct non-training PLDs}}
\State Construct $\mathcal{P}_{\mathrm{label}}$ from the truncated
geometric label-release mechanism

\State Calibrate $\sigma_{\mathrm{proto}}$ for a unit-sensitivity Gaussian
mechanism with budget
$(\epsilon_{\mathrm{proto}},\delta_{\mathrm{proto}})$

\State Construct the Gaussian PLD $\mathcal{P}_{\mathrm{proto}}$

\Statex \Comment{\textbf{Calibrate DP-SGD noise}}
\State Define $\textsc{ComposedEpsilon}(\sigma)$:

\Statex \hspace{\algorithmicindent}
Construct the single-step subsampled Gaussian PLD
$\mathcal{P}_{\mathrm{step}}(\sigma;q,C)$

\Statex \hspace{\algorithmicindent}
$\mathcal{P}_{\mathrm{DP\text{-}SGD}}(\sigma)
\gets
\mathcal{P}_{\mathrm{step}}(\sigma;q,C)^{\circ S}$

\Statex \hspace{\algorithmicindent}
$\mathcal{P}_{\mathrm{total}}(\sigma)
\gets
\mathcal{P}_{\mathrm{label}}
\circ
\mathcal{P}_{\mathrm{proto}}
\circ
\mathcal{P}_{\mathrm{DP\text{-}SGD}}(\sigma)$

\Statex \hspace{\algorithmicindent}
\Return $\epsilon_{\mathcal{P}_{\mathrm{total}}(\sigma)}(\delta)$

\State Use binary search to find
$\sigma_{\mathrm{DP\text{-}SGD}}$ such that
\[
\textsc{ComposedEpsilon}
(\sigma_{\mathrm{DP\text{-}SGD}})
\leq \epsilon
\]

\State \Return
$\sigma_{\mathrm{proto}},
\sigma_{\mathrm{DP\text{-}SGD}}$

\end{algorithmic}
\end{algorithm}

\subsection{Privacy accounting ablation}\label{sec:privacy_accounting_ablation}

Privacy accounting is part of the overall method. When evaluating our method against baselines in Section~\ref{sec:experiments}, we preserve the original basic composition used by the baselines instead of modifying their privacy accounting.

\begin{figure}[h]
    \centering
    \includegraphics{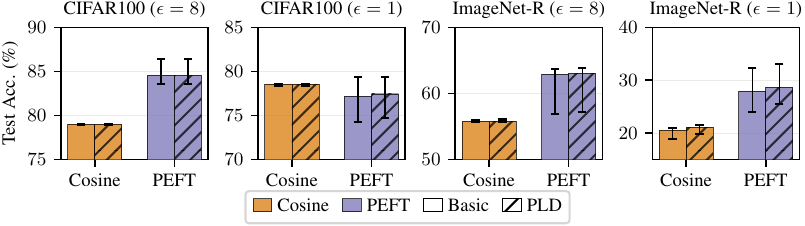}
    \vspace{-3mm}
    \caption{
       Final test accuracy of the cosine classifier and PEFT ensemble under basic and PLD composition on Split-CIFAR-100 and Split-ImageNet-R for $\epsilon\in\{1, 8\}$. Switching from basic to PLD composition results in negligible changes in performance. Bars show the median over five runs, with error bars indicating the minimum and maximum.
    }
    \label{fig:composition_ablation}
\end{figure}

To isolate the effect of privacy accounting from the methodological contributions of our method, we additionally evaluate the cosine classifier and PEFT ensemble using PLD composition. We keep the model architecture, hyperparameters, and training procedure fixed, and change only the composition method. When switching from basic to PLD composition, we only recalibrate the DP noise required to satisfy the same target $(\epsilon,\delta)$ under PLD accounting. Figure~\ref{fig:composition_ablation} and Table~\ref{tab:compositions} show only minor differences between basic and PLD composition. This suggests that the improvements observed for our method are not primarily attributable to the use of tighter privacy accounting.

\begin{table}[ht]
\centering
\caption{
Final test accuracy of the Cosine Classifier and PEFT Ensemble under basic and PLD composition, shown as the tabular version of Figure~\ref{fig:composition_ablation}. Values are reported as
median [minimum, maximum] over five runs.
}
\label{tab:compositions}
\renewcommand{\arraystretch}{1.15}

\begin{tabular}{lllcc}
\toprule
Dataset & $\epsilon$ & Method
& Basic composition & PLD composition \\
\midrule

\multirow{4}{*}{CIFAR-100}
& \multirow{2}{*}{$8$}
& Cosine Classifier
& 79.02 [78.95, 79.05]
& 79.02 [78.95, 79.05] \\
&
& PEFT Ensemble
& 84.56 [83.55, 86.44]
& 84.51 [83.56, 86.39] \\
\cmidrule(lr){2-5}

& \multirow{2}{*}{$1$}
& Cosine Classifier
& 78.53 [78.32, 78.60]
& 78.55 [78.35, 78.60] \\
&
& PEFT Ensemble
& 77.15 [74.29, 79.37]
& 77.44 [74.74, 79.41] \\

\midrule

\multirow{4}{*}{ImageNet-R}
& \multirow{2}{*}{$8$}
& Cosine Classifier
& 55.80 [55.72, 56.03]
& 55.82 [55.75, 56.08] \\
&
& PEFT Ensemble
& 62.90 [56.92, 63.63]
& 63.02 [57.20, 63.92] \\
\cmidrule(lr){2-5}

& \multirow{2}{*}{$1$}
& Cosine Classifier
& 20.50 [18.85, 20.87]
& 21.07 [19.73, 21.55] \\
&
& PEFT Ensemble
& 27.91 [23.99, 32.30]
& 28.56 [25.41, 33.01] \\

\bottomrule
\end{tabular}

\end{table}

\section{Experimental details}\label{app:implementation-details}

\subsection{Evaluation Metrics}\label{app:evaluation_metrics}

We provide the formal definitions of average accuracy and the
forgetting measure used in our experiments, following prior work~\citep{chaudhry2018riemannian, mirzadeh2021, yoon2022, tobaben2026DPCL, wang2024survey}. Let $A_{t,i}$ denote the test accuracy on task $i$ after training on task $t$.

\begin{itemize}[leftmargin=*,topsep=2pt,itemsep=2pt]
    \item \textbf{Average accuracy (AA).} AA measures the model's overall classification performance across all tasks observed so far. After learning task $t$, it is computed as the mean test accuracy over these tasks:
    \begin{equation}
        \mathrm{AA}_t = \frac{1}{t}\sum_{i=1}^{t} A_{t,i}.
    \end{equation}
    Thus, $\mathrm{AA}_T$ denotes the average accuracy across all tasks after learning the final task $T$.

    \item \textbf{Forgetting measure (FM).} FM evaluates memory stability by quantifying how much performance on earlier tasks degrades as new tasks are learned. For an old task $i < t$, forgetting is the difference between the best accuracy previously achieved on that task and its accuracy after training on task $t$:
    \begin{equation}
        \mathrm{FM}_{t,i} =
        \max_{k \in \{1,\ldots,t-1\}} A_{k,i} - A_{t,i}.
    \end{equation}
    The forgetting measure after task $t$ averages this quantity over previously seen tasks:
    \begin{equation}
        \mathrm{FM}_t = \frac{1}{t-1}\sum_{i=1}^{t-1} \mathrm{FM}_{t,i}.
    \end{equation}
    Lower values indicate better retention. At the final step, $\mathrm{FM}_T$ is averaged over the first $T-1$ tasks, since the last learned task $T$ has no subsequent task on which it could be forgotten.
\end{itemize}

We further define the two metrics of the interpretability interface. Both are computed after the final task $T$, by which point every class has a prototype.
\begin{itemize}[leftmargin=*,topsep=2pt,itemsep=2pt]
    \item \textbf{Self-consistency} is the metric of the interpretability interface. After the final task $T$, when a proxy has been obtained for every class, it is the fraction of the $C$ classes whose proxy is assigned to its own prototype:
    \begin{equation}
        \mathrm{Self\text{-}consistency} = \frac{1}{C}\sum_{c=1}^{C} \mathbb{1}\Big[\, \bar{\boldsymbol{z}}(x_c)^\top \tilde{\boldsymbol{p}}_c - \max_{j \neq c} \bar{\boldsymbol{z}}(x_c)^\top \tilde{\boldsymbol{p}}_j > 0 \,\Big].
    \end{equation}
    The indicator is one when the embedding of $x_c$ is closer to the prototype $\tilde{\boldsymbol{p}}_c$ of its own class than to any other prototype, so higher values indicate that more proxies are read as their own class. The check follows fidelity metrics for interpretability methods, which ask whether the model gives the same answer when shown only the interpretation \citep{zheng2024towards, sivaprasad2025comix}. Accordingly, it asks the classifier whether a proxy stands for its prototype, since the meaning of a prototype lies only in the images the classifier assigns to it. The check uses the latent space and decision rule, and requires nothing beyond the released prototypes. Since selection considers the own prototype alone, a proxy can be close to its prototype and still be read as a neighbouring class, which is the failure mode analysed in  Section~\ref{sec:interpretability}.
    \item \textbf{Fidelity} is the fraction of classes whose public proxy is annotated with that class. The label spaces of the two datasets do not align. For example, ImageNet-1K has no \emph{baby} class, but its \emph{diaper} class often shows a baby, which is a CIFAR-100 class, while not every image in that class does. The public images have therefore been labelled with the classes of the private dataset by Claude Sonnet 5.5 \citep{anthropic2026sonnet}. To reduce the effect of run-to-run variation, we conducted five runs in five separate Claude sessions, using the same prompt.
    
    \begingroup\color[rgb]{0,0.35294,0.61176}\small
  \begin{verbatim}
  # labelling the public pool, for a fresh session

  The job: a second pair of eyes on the 50,000 pictures of the public
  pool (`imagenet64`). For each picture, write down every CIFAR-100
  class that is actually visible in it. What comes out of the job is
  one csv, `data/claude_label/claude<N>.csv`, in the same shape as
  `claudeTemplate.csv`:
  row,cifar_idx,cifar_class
  0,78,snake
  1,46,man

  one line per label, so a picture holding four things takes four
  lines, sorted by row then by class index. The labels must be read
  off the pictures and nothing else.

  Three rules, and nothing beyond them. They say how to choose a word,
  never what is in a picture:

  1. Something with no name of its own in CIFAR-100 takes the name of
     the category it belongs to in ordinary speech. A wine glass is a
     `cup`. If no name covers it, let it go unlabelled.
  2. Something that depicts a thing counts as that thing, whether it
     is printed, drawn, carved, a doll or a shop mannequin. A mug with
     a leopard printed on it is `cup` and `leopard`.
  3. Label what you can see well enough to name. A wide scene counts
     when it is a real part of the picture, not when it sits far off
     in the distance.

  Do not open the results or the pictures the search retrieved before
  labelling. Label the picture, not the ImageNet class name printed
  above it. The name says what the class was collected for, not what
  landed in any particular frame, and plenty of pictures hold
  something else entirely.
  \end{verbatim}
  \endgroup
  \begin{table}[h]
  \centering
  \caption{The five annotation runs and their majority vote. A label is one
  class recorded on one image, so an image with several objects contributes several labels. Labelled images are those that carry at least one label. Fidelity is the public proxy scored against that run alone.}
  \label{tab:annotation_runs}
\renewcommand{\arraystretch}{1.15}
  \begin{tabular}{lrrr}
  \toprule
  Run & Labels & Labelled images & Fidelity \\
  \midrule
  1 & 23{,}242 & 19{,}357 & 78/97 \\
  2 & 19{,}920 & 18{,}789 & 79/96 \\
  3 & 20{,}239 & 18{,}997 & 80/96 \\
  4 & 25{,}057 & 21{,}381 & 74/95 \\
  5 & 33{,}056 & 25{,}619 & 78/96 \\
  \midrule
  Majority vote & 21{,}033 & 18{,}974 & 78/96 \\
  \bottomrule
  \end{tabular}
  \end{table}
  Table~\ref{tab:annotation_runs} lists the five runs. They hold 19{,}920 to 33{,}056 labels and give 77.9\% to 83.3\% fidelity on their own, with a standard deviation of 2.1\%. We combine them by majority vote over pairs of an image and a class. A label is kept when at least three of the five runs record it. The vote leaves 21{,}033 labels on 18{,}974 images. Four classes, \emph{flatfish}, \emph{oak tree}, \emph{raccoon} and \emph{shrew}, are found in no image and cannot be scored, which leaves 96 classes. All values in the
  paper use the majority-vote labels. The annotation may miss some objects at 64 by 64 pixels, so the reported fidelity should be read as an approximate lower bound.

\end{itemize}
\subsection{Loss configuration}

For the prototype-based contrastive loss, we set the temperature to $\tau=0.7$. The loss weights in \cref{eq:total-objective} are fixed to $\lambda_{\mathrm{pcl}}=1$, $\lambda_{\mathrm{push}}=10$, and $\lambda_{\mathrm{preserve}}=10$ across all datasets and privacy levels. We selected these values based on preliminary experiments so that the gradient contributions of the individual loss terms are on comparable scales. We kept them fixed in the main experiments to avoid substantially increasing the dimensionality of the hyperparameter search.

For cluster preservation, we generated five orthonormal directions once and kept them fixed throughout training. Along each direction, we constructed synthetic support points in both positive and negative directions at radii $r_k\in\{r,2r,3r\}$, with $r=0.1$.

Following \citet{Aghasanli2025}, we use $L=5$ directions
and an MMD kernel bandwidth of $\sigma_{\mathrm{MMD}}=1$.
We selected $r=0.1$ based on preliminary experiments,
which showed little sensitivity to the radius, and the
observed distances between released pre-projection prototypes.
The radius operates in the frozen backbone feature space,
whereas the MMD bandwidth applies in the projected space.

\subsection{Hyperparameter tuning}\label{app:hyperparameter-tuning}

We perform hyperparameter tuning using Optuna with the Gaussian process sampler for 50 iterations. We optimise the DP-Adam learning rate and batch size, and two privacy allocation hyperparameters: label release fraction, which specifies the fraction of the total privacy allocated to private label release, and $\alpha$, which specifies the fraction of the remaining privacy budget allocated to prototype computation. The corresponding search ranges are summarised in Table~\ref{tab:hpo_ranges}.

\begin{table}[ht]
    \centering
    \caption{Hyperparameter ranges used for tuning.}
    \label{tab:hpo_ranges}
    \renewcommand{\arraystretch}{1.2}

    \begin{tabular}{lcc}
        \toprule
        \textbf{Hyperparameter} & 
        \textbf{Lower bound} & 
        \textbf{Upper bound} \\
        \midrule

        Epochs
        & \multicolumn{2}{c}{40} \\

        Learning rate
        & $10^{-4}$
        & $3 \times 10^{-2}$ \\

        Batch size
        & 512
        & Tuning dataset size \\

        Clipping norm
        & \multicolumn{2}{c}{1} \\

        Noise multiplier
        & \multicolumn{2}{c}{Based on target $\epsilon$} \\

        Alpha ($\alpha$)
        & 0.7
        & 0.9 \\

        Label release fraction
        & \multicolumn{2}{c}{Based on target dataset and target $\epsilon$} \\

        \bottomrule
    \end{tabular}
\end{table}

For each dataset and target privacy budget, we first compute a
deterministic label-release fraction that guarantees the release of all
labels under the label-release mechanism, as
described in Section~\ref{sec:label_release_fraction}. Since this criterion is
conservative, particularly when some classes contain relatively few
samples, we use the resulting value as an upper bound and tune the label-release fraction over smaller values. The search ranges are reported in Table~\ref{tab:label-release-fractions}.

\begin{table}[h]
    \caption{Label release fraction tuning ranges. $\delta=10^{-5}$ for all settings.}
    \centering
    \begin{tabular}{lccc}
        \toprule
        Dataset
        & $\epsilon_{\mathrm{target}}$
        & Lower bound
        & Upper bound \\
        \midrule
        CIFAR-100  & 1 & 0.005 & 0.05 \\
        CIFAR-100  & 8 & 0.001 & 0.01 \\
        ImageNet-R & 1 & 0.01  & 0.50 \\
        ImageNet-R & 8 & 0.01  & 0.10 \\
        \bottomrule
    \end{tabular}
    \label{tab:label-release-fractions}
\end{table}\label{tab:label_release_fraction}

We follow the hyperparameter tuning protocol of
\citet{tobaben2026DPCL} to reduce the computational cost of HPO.
For Split-CIFAR-100 and Split-ImageNet-R, we use the first task of each run for HPO, containing 10 and 20 classes, respectively. We perform HPO separately for each seed, using a 70\% training and 30\% validation split, and select the hyperparameter configuration with the highest validation accuracy. The selected hyperparameters are then kept fixed throughout the continual learning sequence, without retuning on subsequent tasks.

For both target datasets, we linearly scale the expected batch size to maintain a constant subsampling ratio~\citep{koskela2023} and scale the learning rate of Adam by the square root of the corresponding scaling factor, following~\citet{granziol2022,malladi2022}.
The clipping norm is kept fixed, and the number of training epochs is set to 40 for all experiments.

\subsection{Determining the label-release fraction upper bound}
\label{sec:label_release_fraction}

For a candidate fraction $f$, we allocate $f\epsilon$ and $f\delta$ to the
label-release mechanism. From this privacy budget, the mechanism determines
the truncation threshold $k$.

A class $y$ is released if
\[
    |C_t(y)| + Z_y > k,
\]
where $|C_t(y)|$ is the true class count and
$Z_y \sim k\text{-TSGD}(p)$ is the truncated geometric noise.

By definition of the probability mass function of the
$k$-TSGD distribution~\citep{DPPartitionProblemDesfontaines2022},
\[
\Pr(Z_y=z) =
\begin{cases}
    c(1-p)^{|z|}, & z \in [-k,k]\cap\mathbb{Z},\\
    0, & \text{otherwise},
\end{cases}
\]
for a normalizing constant $c$. Hence,
\[
    Z_y \in \{-k,-k+1,\ldots,k\},
\]
and the smallest possible noise realization is $Z_y=-k$.

Therefore, even though the mechanism is stochastic, we can derive a deterministic worst-case guarantee.

The worst case for releasing a class is $Z_y=-k$. Hence,
\[
    |C_t(y)| - k > k,
\]
which gives
\[
    |C_t(y)| > 2k.
\]

Thus, if
\[
    \min_y |C_t(y)| > 2k,
\]
all classes are guaranteed to be released regardless of the sampled noise.

Finally, we use binary search over $f$ to find the smallest privacy-budget
fraction that satisfies this condition. The procedure is summarised in Algorithm~\ref{alg:min-label-release-budget}.

\begin{algorithm}[t]
\caption{Minimum label release fraction for all label release}
\label{alg:min-label-release-budget}
\begin{algorithmic}[1]
\Require Privacy budget $(\epsilon, \delta)$, minimum class count $n_{\min}$, maximum fraction $f_{\max}$, tolerance $\tau$
\Ensure Minimum label-release fraction $f^\star$

\Function{GuaranteedRelease}{$f$}
    \State $\epsilon_{\mathrm{label}} \gets f\epsilon$
    \State $\delta_{\mathrm{label}} \gets f\delta$
    \State
    $
    k \gets
    \left\lceil
    \frac{1}{\epsilon_{\mathrm{label}}}
    \log
    \left(
    \frac{
    \exp(\epsilon_{\mathrm{label}})
    + 2\delta_{\mathrm{label}} - 1
    }{
    (\exp(\epsilon_{\mathrm{label}})+1)\delta_{\mathrm{label}}
    }
    \right)
    \right\rceil
    $
    \State \Return $n_{\min} > 2k$
\EndFunction

\State $l \gets 0$
\State $h \gets f_{\max}$

\While{$h-l > \tau$}
    \State $f \gets (l+h)/2$
    \If{\Call{GuaranteedRelease}{$f$}}
        \State $h \gets f$
    \Else
        \State $l \gets f$
    \EndIf
\EndWhile

\State \Return $h$
\end{algorithmic}
\end{algorithm}

\section{Ablation of loss components}

\begin{figure}[h]
    \centering
    \includegraphics{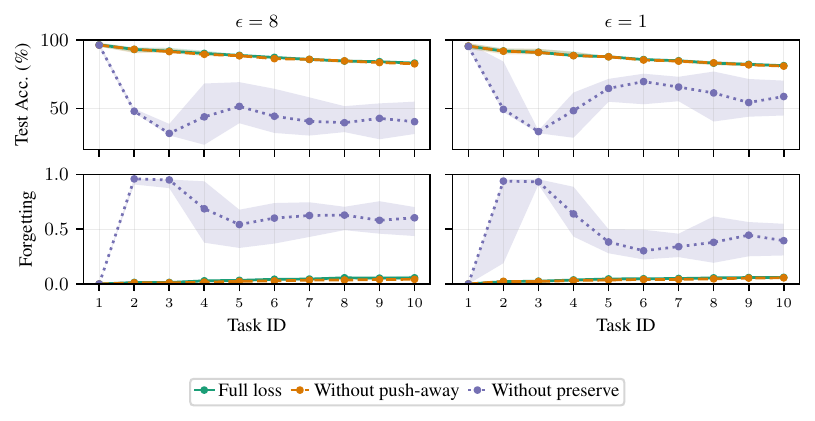}
    \vspace{-3mm}
    \caption{
        Loss ablation on Split-CIFAR-100 at $\epsilon=8$ and $\epsilon=1$. The plots show accuracy (left) and forgetting (right) across tasks for the full loss function and the variants without push-away or preservation. Removing preservation substantially increases forgetting and reduces accuracy, whereas removing push-away has a comparatively small effect. We report the median test accuracy and forgetting per task. The error bars indicate the minimum and maximum values over five repeats with different data splits, with $\delta=10^{-5}$.}
    \label{fig:loss_ablation}
\end{figure}

To evaluate the individual contribution of the three loss components: prototype-based contrastive loss, push-away loss, and preservation loss (described in Section~\ref{subsec:prototype-losses}), we conducted an ablation study on Split-CIFAR-100, as shown in Table~\ref{tab:loss_ablation} and Figure~\ref{fig:loss_ablation}.

\begin{table}[h]
\centering
\caption{Ablation of the proposed loss components on Split-CIFAR-100. We report the final test accuracy (\%) for $\epsilon\in\{1,8\}$. Values are reported as median [minimum, maximum] over five runs.}
\label{tab:loss_ablation}
\renewcommand{\arraystretch}{1.15}

\begin{tabular}{ccc cc}
\toprule
\multicolumn{3}{c}{Loss Function}
& \multicolumn{2}{c}{Final Test Accuracy (\%)} \\
\cmidrule(lr){1-3}
\cmidrule(lr){4-5}

$\mathcal{L}_{\mathrm{pcl}}$
& $\mathcal{L}_{\mathrm{push}}$
& $\mathcal{L}_{\mathrm{preserve}}$
& $\epsilon=8$
& $\epsilon=1$ \\
\midrule

\cmark & \cmark & \cmark & 83.28 [82.51, 83.44] & 81.39 [81.27, 82.14] \\
\cmark & \xmark & \cmark & 82.72 [82.47, 83.25] & 81.05 [80.47, 81.93] \\
\cmark & \cmark & \xmark & 40.43 [31.47, 55.04] & 58.82 [44.97, 70.43] \\

\bottomrule
\end{tabular}
\end{table}

The full loss function, $\mathcal{L} = \mathcal{L}_{\mathrm{pcl}}+\lambda_{\mathrm{push}}\mathcal{L}_{\mathrm{push}} +\lambda_{\mathrm{preserve}}\mathcal{L}_{\mathrm{preserve}}$, achieved the best performance at both privacy levels, reaching 83.28\% for $\epsilon=8$ and 81.39\% for $\epsilon=1$. Removing the push-away loss leads to only a small decrease in performance, whereas removing the preservation loss leads to a much larger drop. Figure~\ref{fig:loss_ablation} further shows that removing the preservation loss results in substantially higher forgetting across tasks, while the full method and the variant without push-away exhibit similar accuracy and forgetting trajectories. These results suggest that the preservation loss is particularly important for maintaining performance, while the push-away loss provides an additional complementary benefit.

We kept all training and privacy hyperparameters fixed to those used by the full method and varied only which loss terms are included. We use the same loss weights as in the main experiments, $\lambda_{\mathrm{pcl}}=1$, $\lambda_{\mathrm{push}}=10$, and $\lambda_{\mathrm{preserve}}=10$, and do not retune the ablated variants. 

Our HPO protocol uses a representative first task, where the preservation loss is zero because no previous classes have been learned. The ablations therefore measure the contribution of each loss under a common hyperparameter configuration within each privacy budget.

\section{Stability–plasticity analysis}\label{app:stability_plasticity}

We further investigate the stability–plasticity trade-off of each by measuring accuracy on newly introduced and previously learned classes throughout training. We consider two metrics:

\begin{itemize}[leftmargin=*,topsep=2pt,itemsep=2pt]
    \item \textbf{Plasticity (current-task accuracy).}
    Accuracy on the classes introduced in task $t$, evaluated
    immediately after training on that task:
    \begin{equation}
        P_t = A_{t,t}.
    \end{equation}

    \item \textbf{Stability (previous-task accuracy).}
    Average accuracy on classes introduced in previous tasks
    after training on task $t$:
    \begin{equation}
        S_t = \frac{1}{t-1}\sum_{i=1}^{t-1} A_{i,t},
        \quad t > 1.
    \end{equation}
\end{itemize}

Here, $A_{i,t}$ denotes accuracy on the test samples from task $i$
after training on task $t$, with predictions made over all classes up to task $t$.

\begin{figure}[h]
    \centering
    \includegraphics{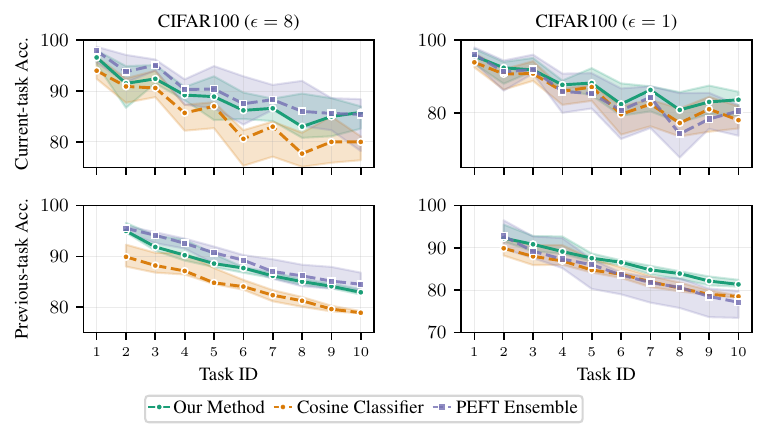}
    \vspace{-3mm}
    \caption{
        Stability--plasticity analysis on Split-CIFAR-100.
        Our method generally achieves higher current-task and previous-task accuracy than the cosine classifier and also outperforms the PEFT ensemble at $\epsilon=1$. We report the median accuracy per task at $\epsilon\in\{1,8\}$, with shaded regions indicating the minimum and maximum over five repeats with different data splits, at $\delta=10^{-5}$.
        }
    \label{fig:stability_plasticity_cifar100}
\end{figure}

\begin{figure}[h]
    \centering
    \includegraphics{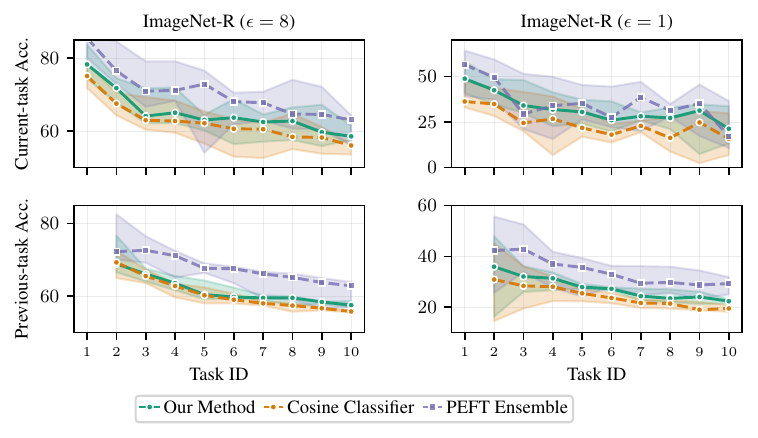}
    \vspace{-3mm}
    \caption{
        Our method achieves modest improvements over the cosine classifier in both current-task and previous-task accuracy, while the PEFT ensemble generally performs best. We report the median accuracy per task at $\epsilon\in\{1,8\}$, with shaded regions indicating the minimum and maximum over five repeats with different data splits, at $\delta=10^{-5}$.
       }
    \label{fig:stability_plasticity_imagenet_r}
\end{figure}

The results on Split-CIFAR-100 and Split-ImageNet-R at $\epsilon\in\{1,8\}$ are shown in Figures~\ref{fig:stability_plasticity_cifar100} and~\ref{fig:stability_plasticity_imagenet_r}, respectively. On Split-CIFAR-100, our method generally achieves higher plasticity and stability than the cosine classifier and also performs better than the PEFT ensemble at $\epsilon=1$. On Split-ImageNet-R, our method provides modest improvements over the cosine classifier, while the PEFT ensemble generally performs best. These results suggest that the learned projection provides additional adaptation capability, although its benefits are more limited on Split-ImageNet-R.

\section{Comparison with non-private continual learning methods}\label{app:non_dp_comparison}

We additionally compare our method with two established non-private continual learning methods, CODA-Prompt (CODA-P)~\citep{coda-prompt} and InfLoRA~\citep{inflora}, on Split-CIFAR-100 and Split-ImageNet-R. All methods are evaluated using the same task configurations: Split-CIFAR-100 consists of 10 tasks with 10 classes per task, while Split-ImageNet-R consists of 10 tasks with 20 classes per task.

Following \citet{inflora}, we evaluate performance using two metrics: final accuracy $\mathrm{ACC}_T$ and averaged accuracy $\overline{\mathrm{ACC}}_T = \frac{1}{T}\sum_{i=1}^{T}\mathrm{ACC}_i$, where $T=10$ denotes the total number of tasks and $\mathrm{ACC}_i$ is defined as
$$
\mathrm{ACC}_i = \frac{1}{i}\sum_{j=1}^{i}a_{i,j}.
$$
Here, $a_{i,j}$ denotes the accuracy on task $j$ after learning task $i$.

Table~\ref{tab:non_dp_comparison} reports the results on Split-CIFAR-100 and Split-ImageNet-R. As expected, the non-private methods achieve higher accuracy, particularly on ImageNet-R. On Split-CIFAR-100, our method achieves a final accuracy of 83.15\% at $\epsilon=8$, compared with 86.62\% for CODA-P and 86.51\% for InfLoRA. On Split-ImageNet-R, our method achieves 57.83\%, compared with 71.47\% and 75.65\%, respectively.

While these results highlight the performance gap between our method and established non-private continual learning approaches, the latter do not provide differential privacy guarantees. Therefore, this comparison serves as an additional reference rather than a privacy-matched benchmark.

\begin{table*}[h]
\centering
\caption{
Comparison with non-private continual learning methods on
Split-CIFAR-100 and Split-ImageNet-R.
We report final and averaged accuracy (\%) over ten tasks.
Values are mean $\pm$ standard deviation over five trials.
CODA-P and InfLoRA results are from
\citet{inflora} and are non-DP.
Our method is $(\epsilon,\delta)$-DP with
$\delta=10^{-5}$.
}
\label{tab:non_dp_comparison}
\begin{tabular}{llcccc}
\toprule
 & & \multicolumn{2}{c}{CIFAR-100} & \multicolumn{2}{c}{ImageNet-R} \\
\cmidrule(lr){3-4}\cmidrule(lr){5-6}
Method & $\epsilon$ & $\mathrm{ACC}_{10}$ $\uparrow$ & $\overline{\mathrm{ACC}}_{10}$ $\uparrow$ & $\mathrm{ACC}_{10}$ $\uparrow$ & $\overline{\mathrm{ACC}}_{10}$ $\uparrow$ \\
\midrule
CODA-P & -- & $86.62 \pm 0.11$ & $91.08 \pm 0.28$ & $71.47 \pm 0.35$ & $75.82 \pm 0.29$ \\
InfLoRA & -- & $86.51 \pm 0.73$ & $91.70 \pm 0.32$ & $75.65 \pm 0.14$ & $80.82 \pm 0.24$ \\
\midrule
Our Method & 1 & $81.58 \pm 0.37$ & $87.43 \pm 0.60$ & $22.56 \pm 1.27$ & $30.30 \pm 1.13$ \\
Our Method & 8 & $83.15 \pm 0.37$ & $88.75 \pm 0.54$ & $57.83 \pm 0.71$ & $63.86 \pm 0.73$ \\
\bottomrule
\end{tabular}
\end{table*}

\section{Experiments on longer task sequences }\label{app:longer_tasks}

To evaluate the stability of our method over longer task sequences, we extend Split-CIFAR-100 from 10 tasks with 10 classes each to 20 tasks with 5 classes each. We compare our method against the cosine classifier and PEFT ensemble at $\epsilon=8$. Following the HPO protocol described in Appendix~\ref{app:hyperparameter-tuning}, we perform 50 hyperparameter optimization trials on the first task.

\begin{figure}[h]
    \centering
    \includegraphics{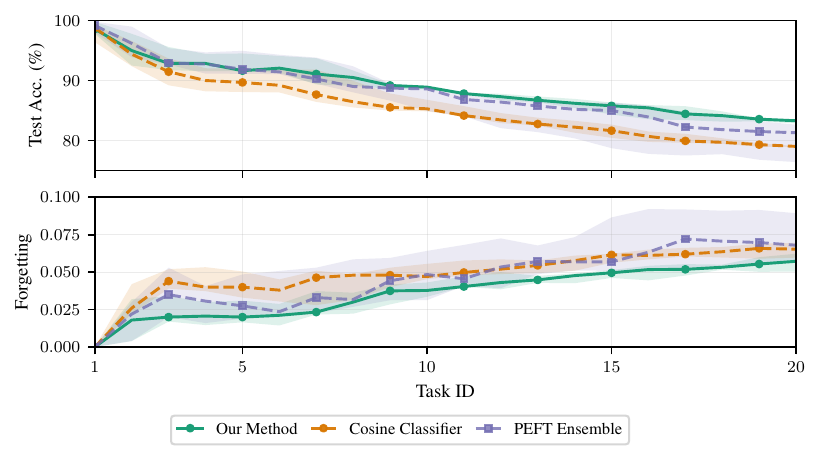}
    \vspace{-3mm}
    \caption{
        Accuracy and forgetting over 20 sequential tasks with 5 classes per task on Split-CIFAR-100 at $\epsilon=8$. Our method maintains higher accuracy and lower forgetting than the cosine classifier and PEFT ensemble throughout the sequence. We report the median per task, with shaded regions indicating the minimum and maximum over five repeats with different data splits, at $\delta=10^{-5}$.
        }
        \label{fig:longer_tasks}
\end{figure}

Figure~\ref{fig:longer_tasks} shows the test accuracy and forgetting across the 20 tasks. Our method consistently achieves higher accuracy and lower forgetting than both baselines as the number of tasks increases. These results suggest that our approach remains effective over longer task sequences, without exhibiting an abrupt degradation in performance.

\paragraph{Memory and computational overhead.} We first analyse the asymptotic computational and memory complexity of our method and the baselines, as summarised in Table~\ref{tab:complexity}. Let $N$ denote the number of current-task samples, $C$ the number of previously learned classes, $M$ the total number of classes, and $T$ the number
of tasks. We denote the trainable projection parameter count by $P$, the parameters and classification head width of the $t$-th PEFT model by $P_t$ and $H_t$, respectively, and the prelinear and projected feature dimensions by $d$ and $h$. We assume fixed feature dimensions, batch size, training epochs, and support points per class.

\begin{table}[h]
    \centering
    \caption{
    Asymptotic per-task computational complexity
    and inference memory beyond the shared frozen
    backbone.
    }
    \label{tab:complexity}
    \small
    \begin{tabular}{lcc}
        \toprule
        Method & Computation & Inference memory \\
        \midrule
        Our Method
        & $O(N(C+1))$
        & $O(P+Mh)$ \\
        PEFT Ensemble
        & $O(N)$
        & $O\!\left(\sum_{t=1}^{T}(P_t+H_t h)\right)$ \\
        Cosine Classifier
        & $O(N)$
        & $O(Md)$ \\
        \bottomrule
    \end{tabular}
    
\end{table}

\begin{figure}[t]
    \centering
    \includegraphics{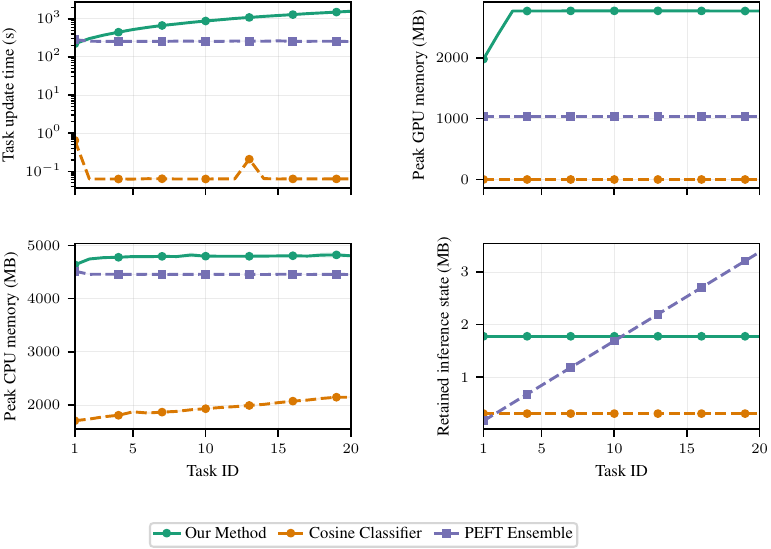}
    \vspace{-3mm}
    \caption{
        Memory and computational overhead across 20 tasks on Split-CIFAR-100 at $\epsilon=8$. We report per-task update time, peak GPU allocated memory, peak CPU RSS, and retained inference state (model parameters and DP prototypes) beyond the shared frozen ViT backbone. Results are means over five seeds. The cosine classifier performs task updates on cached features without GPU usage; its one-time feature extraction is excluded. Our method and the cosine classifier preallocate prototype tables for all 100 classes, resulting in constant retained inference memory across tasks.
        }
        \label{fig:overhead}
\end{figure}

We next empirically measure per-task update time (excluding evaluation and checkpoint saving), peak GPU allocated memory, peak CPU resident set size (RSS), and persistent memory required to retain model parameters and DP prototypes. Figure~\ref{fig:overhead} shows the overhead across tasks, while Table~\ref{tab:overhead} summarizes the first and final tasks. 

Our method's update time increases from 220.7 to 1566.0 seconds across tasks, whereas the PEFT ensemble remains around 250 seconds per task. Despite this increase, peak GPU and CPU memory stabilize at approximately 2.77 GB and 4.8 GB, respectively. After 20 tasks, our method retains 1.78 MB of inference state beyond the shared frozen ViT backbone, compared with 3.38 MB for PEFT ensemble. The constant retained inference memory of our method and the cosine classifier results from preallocating prototype tables for all 100 classes, which is an implementation choice rather than a requirement of either method.

\begin{table}[t]
    \centering
    \caption{
    Computational and memory overhead on Split-CIFAR-100
    with 20 tasks at $\epsilon=8$.
    We report update times for the first (T1) and final (T20)
    tasks, peak GPU and CPU memory at T20, and retained
    inference state beyond the shared frozen ViT backbone
    after T20. Values are means $\pm$ standard deviations
    over five seeds, except retained state. The cosine classifier performs task updates on cached features without GPU usage; its one-time feature extraction is excluded.}
    \label{tab:overhead}
    \resizebox{\columnwidth}{!}{%
    \begin{tabular}{lccccc}
        \toprule
        Method
        & Time T1 (s)
        & Time T20 (s)
        & GPU T20 (MB)
        & CPU T20 (MB)
        & Retained state (MB) \\
        \midrule
        Our Method
        & $220.7 \pm 10.9$
        & $1566.0 \pm 54.3$
        & $2766.5 \pm 0.8$
        & $4804.9 \pm 20.1$
        & $1.78$ \\
        PEFT Ensemble
        & $281.6 \pm 10.3$
        & $251.6 \pm 6.6$
        & $1039.8 \pm 0.0$
        & $4452.2 \pm 8.4$
        & $3.38$ \\
        Cosine Classifier
        & $0.647 \pm 0.024$
        & $0.063 \pm 0.001$
        & $0.0 \pm 0.0$
        & $2145.7 \pm 18.8$
        & $0.31$ \\
        \bottomrule
    \end{tabular}%
    }
\end{table}

\section{Domain-incremental learning setting}\label{app:domain_incremental}

To evaluate the robustness of our method under distribution shifts, we extend our experiments to the domain-incremental learning setting. Unlike class-incremental learning, where new classes are introduced sequentially, domain-incremental learning considers changes in the input data distribution across tasks while maintaining a shared set of classes.

\paragraph{Experimental setup.} We evaluate our method on CORe50~\citep{core50}, following the 11-task configuration of~\citet{Aghasanli2025}, where each task corresponds to a different session (s1-s11) capturing objects under varying conditions. We compare our method against PEFT ensemble and cosine classifier baselines. All methods are evaluated under $\epsilon=8$ using seed 0.

We follow the same hyperparameter optimisation protocol as in our main experiments. Specifically, hyperparameters are optimised on the first task, and the selected configuration is used for subsequent tasks with the corresponding scaling procedure.

\begin{figure}[h]
    \centering
    \includegraphics{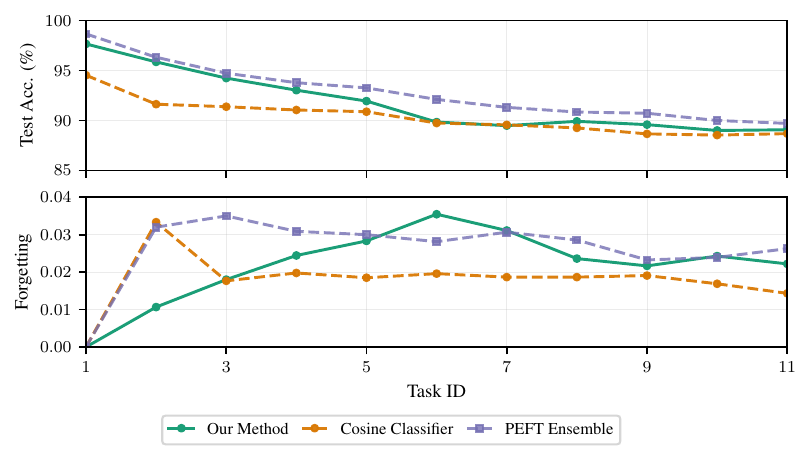}
    \vspace{-3mm}
    \caption{
        Test accuracy and forgetting across 11 tasks on CORe50 under $\epsilon=8$ using seed 0. The PEFT ensemble achieves the highest accuracy, while our method generally outperforms the cosine classifier in earlier tasks and performs comparably to the other methods in later tasks.
        }
        \label{fig:core50_domain_incremental}
\end{figure}

\paragraph{Results.} Figure~\ref{fig:core50_domain_incremental} presents the test accuracy and forgetting across 11 tasks on CORe50. The PEFT ensemble consistently achieves the highest accuracy, while our method generally outperforms the cosine classifier in earlier tasks and performs comparably in later tasks. The performance gap between the methods narrows as more domains are introduced, with all three methods achieving approximately 89–90\% accuracy after the final task. In terms of forgetting, the cosine classifier generally exhibits lower forgetting, but also lower accuracy, particularly in the earlier tasks, so forgetting should be interpreted jointly with task performance. Our method achieves competitive accuracy and moderate forgetting, which shows its applicability to domain-incremental learning under differential privacy.

\section{Interpretability interface details}

\subsection{Translator}\label{app:translator}
The translator $B$ of Section~\ref{subsec:visualizing-prototypes} builds on \citet{maiorca2023latent}, who show that a map between the latent spaces of two separately trained encoders can be estimated in closed form, as a linear transformation, from a set of parallel anchors. We apply this idea to map the latent space into the $\psi$ space, with three differences. $B$ is trained on public images only, yet applied to DP prototypes of the private dataset, an input it never sees during training. We minimize cosine rather than Euclidean distance, since both spaces are used through cosine similarity. This objective has no closed-form minimiser, so $B$ is trained by gradient descent whether it is linear or not. And since the two spaces differ in dimension, we use a two-layer MLP instead of a linear map, which lowers the held-out cosine distance from $0.19$ to $0.18$.

$B$ was trained on the 50{,}000 images of ImageNet-1k, the same pool used for the public proxy. Each image was embedded once with the classifier and once with $\psi$, giving the input and target of $B$. The two encoders need not share an input resolution, as each resizes the image with its own preprocessing before embedding. In this experiment, both take $224 \times 224$ inputs, to which the $64 \times 64$ public images are upsampled. $B$ minimises $1 - \bar{\boldsymbol{z}}_\psi(x)^\top B(\bar{\boldsymbol{z}}(x)) / \lVert B(\bar{\boldsymbol{z}}(x)) \rVert$ averaged over the images.  It maps the 512-dimensional latent space to the 1024-dimensional space of $\psi$ through 2048 hidden units, and was trained for 60 epochs with AdamW, with 10\% of the images reserved for validation. Since the decoder that consumes the translated prototype reads the norm of its input as well as its direction, the output of $B$ is rescaled to the median norm of the class-mean CLIP embeddings of the public dataset, so that a translated prototype has the length of a class-level embedding.

\subsection{Failure cases in two proxies}\label{app:eval_failures}
Table~\ref{tab:proxy_eval_class_list} lists every class on which at least one proxy fails. \emph{Forest}, \emph{maple tree} and \emph{willow tree} retrieve landscapes in which a mountain, a house or another tree species dominates, while \emph{cloud} and \emph{mouse} retrieve plausible images whose nearest prototype is a close neighbour. The generated failures are all confusions between visually close classes and most are near ties, with \emph{shrew} read as a mouse, \emph{boy} as a baby, \emph{plain} as a sea, \emph{road} as a train and \emph{oak tree} as a forest. Only \emph{flatfish} fails for both proxies, read as a ray in either case.

The same table can also explain the threshold behaviour, where $s_{\min}=0.70$ and $0.75$ both fall short of $0.73$. Three classes on which the generated proxy fails, \emph{boy}, \emph{lobster} and \emph{shrew}, sit just below this band at $0.67$ to $0.68$ and are handed over first, which is the cost of $-3$ that every threshold above $0.68$ pays. Another three, \emph{oak tree}, \emph{road} and \emph{street car}, sit at $0.74$ to $0.75$, right where \emph{cloud} would be reached, so raising the threshold to recover \emph{cloud} loses more than it gains. The threshold of $0.73$ is thus not a tuned value, but the only gap in which the public failures can be handed over without the second group.
\begin{table}[ht]
\centering
\caption{
Classes on which at least one proxy fails on Split-CIFAR-100 ($\epsilon=8$). Sim.\ is the cosine similarity between the proxy and its own prototype, margin its lead over the closest other prototype, and read as the class the classifier assigns the proxy to.
}
\label{tab:proxy_eval_class_list}
\renewcommand{\arraystretch}{1.15}
\small
\begin{tabular}{llcclccl}
\toprule
 & & \multicolumn{3}{c}{Public proxy} & \multicolumn{3}{c}{Generated proxy} \\
\cmidrule(lr){3-5}\cmidrule(lr){6-8}
Outcome & Class & Sim. & Margin & Read as & Sim. & Margin & Read as \\
\midrule
\multirow{7}{*}{Public fails}
 & cloud  & 0.75 & $-0.013$ & sea  & 0.63 & $+0.094$ & cloud   \\
 & forest & 0.73 & $-0.082$ & mountain & 0.49 & $+0.050$ & forest  \\
 & man  & 0.66 & $-0.005$ & woman & 0.36 & $+0.049$ & man \\
 & maple tree & 0.71 & $-0.017$ & house& 0.61 & $+0.048$ & maple tree  \\
 & mouse   & 0.70 & $-0.041$ & hamster  & 0.49 & $+0.039$ & mouse   \\
 & pine tree & 0.72 & $-0.087$ & mountain & 0.57 & $+0.019$ & pine tree \\
 & willow tree & 0.73 & $-0.011$ & oak tree & 0.57 & $+0.012$ & willow tree \\
\midrule
\multirow{7}{*}{Generated fails}
 & boy & 0.68 & $+0.006$ & boy   & 0.48 & $-0.009$ & baby   \\
 & lobster & 0.68 & $+0.213$ & lobster   & 0.55 & $-0.033$ & crab   \\
 & oak tree & 0.74 & $+0.011$ & oak tree  & 0.56 & $-0.028$ & forest \\
 & plain   & 0.78 & $+0.088$ & plain & 0.56 & $-0.005$ & sea\\
 & road& 0.74 & $+0.161$ & road  & 0.52 & $-0.003$ & train  \\
 & shrew   & 0.67 & $+0.075$ & shrew & 0.57 & $-0.015$ & mouse  \\
 & streetcar & 0.75 & $+0.084$ & streetcar & 0.58 & $-0.010$ & train \\
\midrule
Both fail & flatfish & 0.59 & $-0.035$ & ray & 0.39 & $-0.039$ & ray \\
\bottomrule
\end{tabular}
\end{table}

\subsection{Generated candidates}\label{app:gen_candidates}
\begin{figure}[h]
    \centering
    \includegraphics[width=\textwidth]{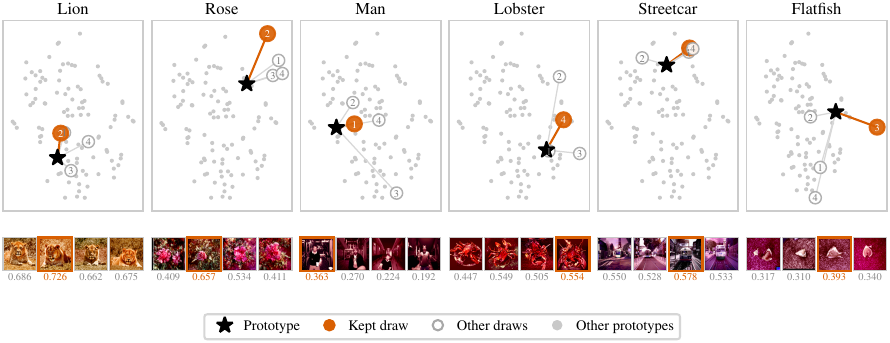}
    \vspace{-5mm}
    \caption{
    All four generated candidates for six prototypes, with the kept candidate highlighted. Numbers give the cosine similarity to the prototype in the latent space.
    }
    \label{fig:gen_candidates}
\end{figure}

The generated proxy is the closest of four candidates drawn with different seeds. For well-formed prototypes such as \emph{lion}, the candidates vary in pose and background but depict the same object at similar distance from the prototype, so any of them would serve as a proxy (Figure~\ref{fig:gen_candidates}). For \emph{rose}, one draw is clearly closer than the rest, yet all four are still assigned to their class, as are all draws of \emph{man} but one, despite their low similarity. For \emph{lobster}, no draw is assigned to its class, so a different seed would not have changed the outcome. \emph{streetcar} and \emph{flatfish} show the limit of the nearest-candidate rule. In both cases two of the four draws are assigned to the correct class, but the draw closest to the prototype is not, and it is the one kept.
\subsection{Self-consistency and comparison with fidelity}\label{app:fid_public_prox}
\begin{table}[h]
  \centering
  \caption{Public proxies on which self-consistency or fidelity fails on
  Split-CIFAR-100 ($\epsilon=8$). Sim. is the cosine similarity between the proxy and its own prototype. Label is the label the annotation gives the proxy, or none.}
  \label{tab:fid_fail}
  \begin{tabular}{llcl}
  \toprule
  Outcome & Public proxy & Sim. & Label \\
  \midrule
  \multirow{12}{*}{\shortstack[l]{Self-consistency passes,\\fidelity fails}}
   & bridge       & 0.68 & sea     \\
   & can          & 0.65 & bottle  \\
   & castle       & 0.73 & plain   \\
   & caterpillar  & 0.63 & snake   \\
   & dolphin      & 0.75 & shark   \\
   & pickup truck & 0.72 & none    \\
   & plate        & 0.66 & none    \\
   & porcupine    & 0.67 & leopard \\
   & rose         & 0.66 & none    \\
   & skyscraper   & 0.63 & none    \\
   & wardrobe     & 0.68 & none    \\
   & worm         & 0.72 & snake   \\
  \midrule
  \multirow{2}{*}{\shortstack[l]{Self-consistency fails,\\fidelity passes}}
   & man          & 0.66 & man     \\
   &           &  &      \\
   \midrule
  \multirow{7}{*}{\shortstack[l]{Self-consistency fails,\\fidelity fails}}
   & cloud        & 0.75 & none     \\
   & forest       & 0.73 & mountain \\
   & maple tree   & 0.71 & forest, house \\
   & mouse        & 0.70 & hamster  \\
   & pine tree    & 0.72 & mountain \\
   & willow tree  & 0.73 & none     \\
  \bottomrule
  \end{tabular}
  \end{table}
Table~\ref{tab:table_proxies_score} reports self-consistency for each proxy method. For \emph{lion}, for example, both methods produce an image that the classifier matches with positive margin (Figure~\ref{fig:plotting_ii}). When a proxy fails, the classifier assigns it to a visually similar neighbouring class.

A closer look at similarity and margin in Figure~\ref{fig:plotting_ii} shows what these failures consist of (Appendix~\ref{app:eval_failures} for all cases). A public proxy is a real photograph and often shows more than the intended object. Its similarity can therefore be as high as that of a correct proxy, while the margin reveals where the rest of the image leads (Figure~\ref{fig:plotting_ii}, top). For example, the public proxy of \emph{pine tree} has a similarity of $0.72$ to its prototype, yet the image shows trees against a mountain range and is assigned to \emph{mountain} with a margin of $-0.09$ for \emph{pine tree}. The generated proxy often depicts a single object and can fail when that object could also belong to a neighbouring class. A class prototype is the average of many images and may lose the details that separate the class from a close neighbour \citep{ye2023ip}, which the decoder then fills in \citep{ramesh2022hierarchical}. Its \emph{street car} is a tram in every draw, but the averaged prototype may keep little of what sets a tram apart from a train, and the kept draw, shown head-on on its tracks, is read as a train with a margin of $-0.01$ for \emph{street car} (Figure~\ref{fig:plotting_ii}, bottom).

The gate takes advantage of these different failure patterns. With $s_{\min}=0.73$, 46 classes are routed to the generated proxy, which recovers six of the eight public failures. At $0.70$, the classes handed over first include those the generated proxy itself fails, such as \emph{lobster}, and self-consistency is 92\%. A higher threshold recovers \emph{cloud} but hands over classes the public proxy had right, such as \emph{streetcar}, and at $0.75$ self-consistency is 93\%. The useful range is therefore narrow, since the classes each proxy misses lie close together in similarity.

Fidelity checks the public proxies from outside the classifier.
Table~\ref{tab:fid_public_proxy} uses majority-vote labels, and the annotation protocol is given in Appendix~\ref{app:evaluation_metrics}. Of the 78 public proxies confirmed by the annotation, 77 are also assigned to their own prototype. Self-consistency fails on 7 scored classes. In 4 of these, \emph{forest}, \emph{maple tree}, \emph{mouse} and \emph{pine tree}, the annotation names the neighbouring class the classifier chose instead (Table~\ref{tab:fid_fail}), so the proxy is indeed off its class. For 7 of the 12 public proxies that pass self-consistency alone, the annotation names a different class, such as \emph{bottle} for \emph{can}. These are the cases the nearest-prototype rule cannot detect on its own. Only one class, \emph{man}, is confirmed by the annotation but assigned to the neighbouring prototype \emph{woman}. The image shows a man with long hair (Figure~\ref{fig:plotting_ii}). The gate hands over most of the 12 classes that pass self-consistency alone. Given how differently the two proxies produce the image, the same type of label check might not be suitable for the generated proxy.

\end{document}